\documentclass[letterpaper]{article} % DO NOT CHANGE THIS
\usepackage{aaai2027}  % DO NOT CHANGE THIS
\usepackage[hyphens]{url}  % DO NOT CHANGE THIS
\usepackage{graphicx} % DO NOT CHANGE THIS
\usepackage{natbib}  % DO NOT CHANGE THIS AND DO NOT ADD ANY OPTIONS TO IT
\usepackage{caption} % DO NOT CHANGE THIS AND DO NOT ADD ANY OPTIONS TO IT
\usepackage{algorithm}
\usepackage{newfloat}
\usepackage{listings}
\DeclareCaptionStyle{ruled}{labelfont=normalfont,labelsep=colon,strut=off} % DO NOT CHANGE THIS
\floatstyle{ruled}
\newfloat{listing}{tb}{lst}{}
\floatname{listing}{Listing}

\usepackage{booktabs}

\title{DUET: Dual-Axis View Differentiation for Deep Graph Clustering (Full Paper)}
\author {
    Jiayi Qu,
    Longlong Lin\corresponding    
}
\affiliations {
   Southwest University, Chongqing, China\\
    qjy20041018@email.swu.edu.cn, longlonglin@swu.edu.cn
}

\usepackage{mathtools}
\usepackage{algpseudocode}
\usepackage{multirow}
\usepackage{makecell}
\usepackage{array}
\usepackage{amsmath}
\usepackage[shortlabels]{enumitem}
\usepackage{bbding}
\usepackage{pifont}
\usepackage{xcolor}
\usepackage{amssymb}
\usepackage{adjustbox}
\usepackage{bm}
\usepackage{xspace}
\newtheorem{definition}{Definition}
\newtheorem{lemma}{Lemma}

\newenvironment{proof}{\par\noindent\textit{Proof.}\ }{\hfill$\square$\par}
\newtheorem{theorem}{Theorem}

\newcommand{\ourmodel}{\textit{DUET}\xspace}
\newcommand{\stitle}[1]{\vspace{0.5ex}\noindent\textbf{#1}}

\begin{document}

\maketitle
% \begin{abstract}
% Graph clustering has recently benefited from contrastive
% representation learning. However, existing contrastive deep
% graph clustering methods refine either node attributes or
% graph topology in isolation, while implicitly assuming the
% other side is reliable---an assumption that breaks down on
% real-world graphs with noisy attributes and corrupted edges.
% Moreover, the refinement procedures themselves are typically
% optimized for general representation quality rather than for
% the downstream clustering objective, allowing cluster-irrelevant
% signals to dominate the learned graph. In this paper, we propose
% \ourmodel, a unified framework that performs \emph{co-refinement}
% of attributes and topology under explicit cluster guidance.
% Specifically, \ourmodel\ first employs a Hybrid Frequency
% Augmentation module to produce denoised yet discriminative
% attributes, then leverages an Attribute-Informed Topology
% refinement module to reconstruct multi-hop semantic
% connectivity via Personalized PageRank on a node-attribute
% bipartite graph, and finally uses a Cluster-Guided
% Contrastive objective to steer both refinement steps toward
% the clustering goal. Extensive experiments on five benchmark
% datasets demonstrate that \ourmodel\ achieves competitive or
% superior performance against state-of-the-art graph
% clustering methods, with particularly pronounced gains on
% datasets where the original topology is noisy or sparse.
% \end{abstract}

\begin{abstract}
Contrastive learning has become a prominent deep graph
clustering paradigm by aligning augmented views to learn cluster-friendly representations. Despite their success, existing methods still suffer from two limitations. First,
their views are usually differentiated along a single axis, either attributes or topology, which may produce homogeneous views dominated by
similar low-pass signals. Such homogenization can weaken boundary-level
discrimination and restrict the discovery of long-range cluster
membership. Second, cluster-guided supervision is often treated as a
beneficial auxiliary objective. However, our empirical study shows that this assumption does not hold uniformly: the same cluster-guided loss
improves accuracy by up to $1.53\%$ on some datasets but degrades it by
as much as $6.36\%$ on others, a behavior we call the \textit{Polarity
Latency Phenomenon} (PLP). To address these issues, we propose
\textit{DUET}, a dual-axis contrastive graph clustering framework. Specifically, \textit{DUET} first constructs a spectral-axis view through the proposed Community--Boundary
Spectral Composition strategy, which combines residual low-pass community
evidence with a Laplacian high-pass term to provide a controllable
boundary-sensitive response. Then, it constructs a topological-axis
view through the proposed Attribute-Routed Topology Reconstruction technique, which
uses node--attribute--node graph diffusion to induce sparse long-range
connections before propagating the original attributes. Finally, to address the PLP issue, it introduces Polarity Probing, a
lightweight probe-then-decide mechanism that activates the
cluster-guided loss and retains it only when the unsupervised silhouette score improves beyond a margin.
 Extensive experiments on five real-world attributed graphs demonstrate that \textit{DUET}
achieves superior performance when compared to eight baselines. 
\end{abstract}

\begin{links}
\link{Code}{https://github.com/swu-graph-lab/DUET}
\end{links}

\section{Introduction}
\label{sec:intro}

Attributed graph clustering aims to partition nodes into
disjoint clusters, where nodes in the same cluster are expected to be both
densely connected and semantically coherent. As a fundamental unsupervised learning task, it supports numerous applications, such as community detection in social
networks, functional module discovery in protein interaction networks,
and topical organization in citation networks ~\cite{liu2022survey,lin2025conductance,lin2026ncsac}. Recent deep graph
clustering methods combine graph neural
encoders~\cite{kipf2017gcn} with self-supervised
objectives, substantially improving clustering performance. Among them,
contrastive learning-based methods~\cite{liu2023scgc,liu2023hsan} have
become a prominent paradigm: they construct two augmented views,
align matched nodes across views, separate mismatched nodes, and thereby
learn cluster-friendly representations.

%Despite these advances, we find that the effectiveness of contrastive graph clustering is still limited by two under-examined design choices: how the two views are differentiated, and whether cluster-level supervision should be injected during training.

Existing contrastive graph clustering methods usually differentiate their
views along a single axis, either attributes or topology.
Attribute-centered designs use feature smoothing, masking, or noise
injection~\cite{zhu2020grace,zhu2021gca,you2020graphcl,liu2023scgc},
whereas topology-centered designs rely on edge dropping, graph diffusion,
or structure refinement~\cite{yang2024graphlearner}. Cluster-guided supervision is also often treated as a beneficial
auxiliary objective~\cite{yang2023ccgc,zhao2021gdcl,liu2023hsan},
typically using pseudo-labels produced by
$K$-means~\cite{macqueen1967kmeans} for contrastive or self-training
supervision. These
strategies are intuitively appealing because view augmentation supplies the
contrastive signal, and cluster-guided supervision is expected to sharpen
cluster boundaries. But both assumptions become fragile once the
view pair and the supervision signal are examined from the clustering perspective, exposing the following two limitations.

\stitle{(1) View Homogenization.}~
Current methods differentiate the two contrastive views along only one
axis: either attributes are changed while the topology is shared, or the
topology is changed while the attributes are shared. As a result, the
two views can remain homogeneous in the signals they deliver to the
encoder. For example, in attribute-only augmentation, both views are propagated over
the same graph structure and inherit similar low-pass smoothing effects.
In topology-centered augmentation, changing the graph does not itself
guarantee complementary frequency responses, and both views may remain
dominated by similar low-pass signals. This
homogenization may harm clustering in two ways. First, near cluster
boundaries, discriminative high-frequency components can be suppressed
by low-pass propagation, weakening the contrastive objective's ability to
preserve boundary separation. Second, same-cluster nodes separated by long graph distances may remain
unreachable under local propagation and cannot be consistently
pulled together.

\begin{figure}[t]
\centering
\includegraphics[width=1\linewidth]{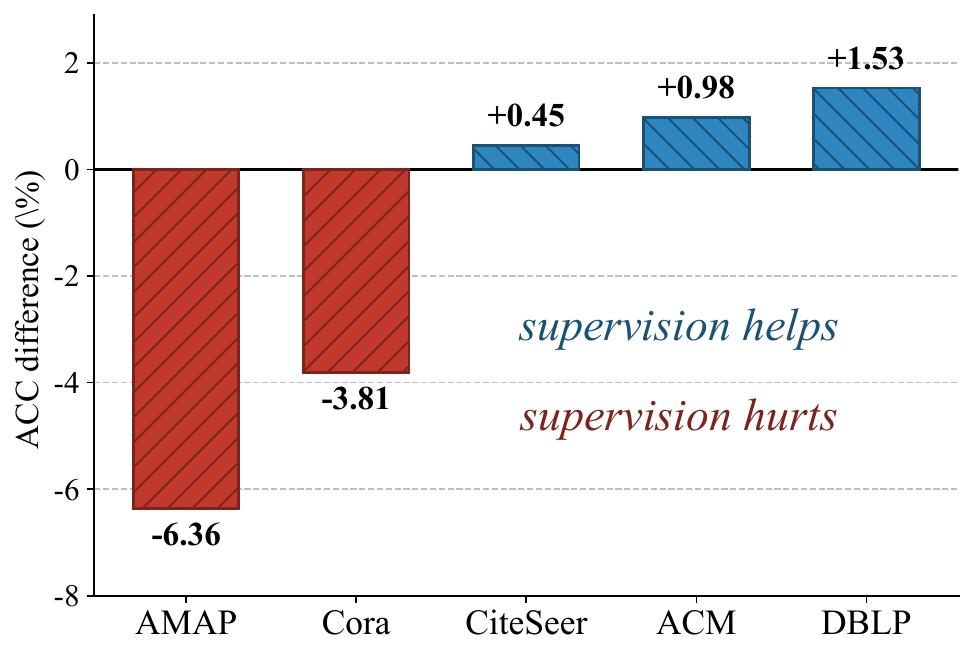}
\caption{Illustration of the Polarity Latency Phenomenon. Activating the same cluster-guided loss (measured by $\rho(\mathcal{D}) = \mathrm{ACC}_{\lambda^{*}} - \mathrm{ACC}_{0}$) improves accuracy by up to $1.53\%$ (DBLP) but degrades it by $6.36\%$ (AMAP).}
\label{fig:plp}
\end{figure}

\stitle{(2) Polarity Latency Phenomenon.}
Cluster-guided objectives are commonly assumed to be beneficial once
reasonable pseudo-labels are available. Our empirical analysis shows
that this assumption does not hold uniformly. As shown in
Figure~\ref{fig:plp}, activating the same cluster-guided loss
improves accuracy by up to $1.53\%$ on some datasets but degrades it by as much as $6.36\%$ on others. We refer to this dataset-dependent
sign of the supervision effect as the  \emph{Polarity Latency Phenomenon}
(PLP). PLP indicates that the issue is not merely how strongly the
cluster-guided loss should be weighted, but whether this loss should be
used at all. A naive response to PLP is to tune the cluster-guided loss coefficient $\lambda_{\mathrm{clus}}$ for each
dataset. This remedy is invalid in the fully unsupervised setting:
without a labeled validation set, selecting the best value of
$\lambda_{\mathrm{clus}}$ would implicitly rely on test labels. Therefore, what is
needed is not another supervised hyperparameter search, but an
unsupervised training-time signal that can estimate the polarity of
cluster supervision before it is permanently adopted.

To address these limitations, we propose \ourmodel, a fully unsupervised
graph clustering framework that combines functionally differentiated
spectral- and topological-axis views with polarity-aware optimization. For View Homogenization, \ourmodel constructs two
complementary views. The first is a \emph{spectral-axis} view constructed by
Community--Boundary Spectral Composition (CBSC), which combines residual
low-pass community evidence with a Laplacian high-pass term to provide
a controllable boundary-sensitive response; Lemma~\ref{lem:cbsc}
characterizes its gain over a pure low-pass branch. The second is a \emph{topological-axis} view built by Attribute-Routed
Topology Reconstruction (ARTR), which changes not the frequency response
but the reachability of the propagation. Building on node--attribute
bipartite PPR~\cite{liu2025coata}, ARTR separates routing from
propagation: smoothed routing attributes decide \emph{which} long-range
pairs become connected, whereas the \emph{original} attributes are
propagated on the resulting topology, so that the view acquires
long-range connectivity without a second round of smoothing.
Lemma~\ref{lem:artr} shows that the induced affinity is not bounded by
the propagation horizon. Structural consistency anchors both
functionally differentiated views to the input graph.
For PLP, \ourmodel introduces Polarity Probing (PoPr), a lightweight
probe-then-decide procedure that treats cluster supervision as a decision
variable rather than a default choice. PoPr temporarily activates the cluster-guided loss during a short trial,
measures the resulting change in the unsupervised
silhouette score~\cite{rousseeuw1987silhouette}, and retains the loss
only when the improvement exceeds a margin. Its decision behavior is characterized under a margin-separation condition (Theorem~\ref{thm:soundness}).  Our contributions are summarized as follows.

\stitle{Clustering-Oriented Dual-Axis View Design.}~
We identify View Homogenization and argue that breaking it requires the
paired views to differ in \emph{what they can reach}, not only in
\emph{which frequencies they pass}. We instantiate this principle with
two functionally differentiated axes: CBSC composes community and
boundary responses on the original topology, and ARTR routes attributes through a
node--attribute bipartite graph to obtain a sparse, hop-unbounded
topological axis. To our knowledge, this is
the first clustering framework in which the two contrastive views are
differentiated along a spectral and a topological axis simultaneously.

\stitle{Polarity-Aware Cluster Supervision.}~
We reveal and formalize PLP, showing that the same cluster-guided loss can help or hurt depending on datasets. We further develop PoPr, an unsupervised probe-then-decide procedure whose decision is characterized under a margin-separation condition.

\stitle{Comprehensive Experiments.}
Experiments on five attributed graph benchmarks show that DUET achieves the best overall performance among eight baselines, ranking first on 16 of 20 dataset--metric pairs. All 25 seed-level PoPr decisions on DUET match the
retrospectively better fixed gate while adding less than
$0.4\%$ wall-clock overhead.
\section{Related Work}

\noindent\textbf{Deep Graph Clustering.}~
Early deep graph clustering methods combine autoencoder-based
reconstruction with graph propagation and self-training, as represented
by DAEGC, SDCN, and DFCN~\cite{wang2019daegc,bo2020sdcn,tu2021dfcn}.
More recent methods, including DCRN, SCGC, HSAN, and S$^3$GC, improve
discrimination through correlation reduction, neighborhood consistency,
hard-sample awareness, or scalable
objectives~\cite{liu2022dcrn,liu2023scgc,liu2023hsan,devvrit2022s3gc},
while GraphLearner and CONVERT learn or recover reliable
augmentations~\cite{yang2024graphlearner,yang2023convert}, and later
work fuses structural cues or stages the self-supervision. PolyGCL pairs low- and high-pass views directly~\citep{chen2024polygcl},
following the insight of~\citet{bo2021fagcn}; both branches there remain
spectral, leaving node reachability unchanged. Conversely,
pairing the input graph with a diffusion view~\cite{hassani2020mvgrl}
changes reachability but keeps both branches low-pass. Neither line
therefore differentiates the pair along both axes: community--boundary
spectral composition and long-range attribute-routed reconstruction
remain entangled. By contrast, cut-based methods optimize normalized-cut or conductance objectives~\cite{lin2024psmc,lin2025provable,lin2026biclique,wang2026lnahc}.
Bipartite node–attribute PPR has been applied to semi-supervised augmentation in CoATA~\cite{liu2025coata}, where diffused attributes both decide edges and serve as features; in DUET the diffusion only routes, the original attributes propagate, the support is binarized, and the reconstruction forms one axis of a spectral–topological pair rather than a same-axis replica of the input graph.

%CoATA reconstructs bipartite-PPR topology within a supervised shared-GNN framework~\cite{liu2025coata}, whereas DUET couples ARTR with an explicit CBSC spectral view for fully unsupervised clustering (see Appendix~C for an extended comparison).

\noindent\textbf{Cluster-Guided Contrastive Learning.}~
Recent methods inject latent cluster structure through pseudo-label-based
debiasing, high-confidence pair selection, learned-structure refinement,
or prototype alignment~\cite{zhao2021gdcl,yang2023ccgc,deng2025thesaurus,ni2026ahc}.
These mechanisms adapt which samples, pairs, structures, or prototypes
carry supervision, but do not evaluate the more fundamental question of
whether cluster guidance should be retained on a given dataset.
General multi-task weighting rebalances predefined objectives according
to gradients, training rates, or uncertainty~\cite{chen2018gradnorm,
liu2019dwa,kendall2018uncertainty}, but likewise does not explicitly
test whether an auxiliary objective is beneficial.
Rethinking studies further reveal that unreliable negatives or
pseudo-supervision can cause false repulsion or feature
drift~\cite{xia2022progcl,shaheen2025rdc}.
PoPr instead probes cluster guidance and retains or rolls back the
entire loss accordingly.
\section{Preliminaries}

Let $G=(V,E,\mathbf{X})$ be an undirected attributed graph with
$N=|V|$ nodes, edge set $E\subseteq V\times V$, binary adjacency
matrix $\mathbf{A}\in\{0,1\}^{N\times N}$, and node attributes
$\mathbf{X}\in\mathbb{R}^{N\times F}$. Following standard graph
normalization~\cite{kipf2017gcn}, let
$\widetilde{\mathbf{A}}=\mathbf{A}+\mathbf{I}$ and
$\widetilde{\mathbf{D}}$ be its degree matrix; we define
$\hat{\mathbf{A}}=\widetilde{\mathbf{D}}^{-1/2}
\widetilde{\mathbf{A}}\widetilde{\mathbf{D}}^{-1/2}$ and
$\hat{\mathbf{L}}=\mathbf{I}-\hat{\mathbf{A}}$.
Deep attributed graph clustering aims to learn node representations
$\mathbf{Z}\in\mathbb{R}^{N\times d}$ without labels such that
$K$-means partitions $V$ into $C$ disjoint clusters. Ground-truth labels are used only for evaluation, not for optimization or PoPr
decisions.

\begin{definition}[Residual Low-Pass Operator]
\label{def:residual_lowpass}
Given a normalized propagation matrix $\mathbf{S}$, a
propagation order $T$, and a residual coefficient
$\alpha\in(0,1)$, the residual low-pass operator
$\operatorname{Prop}_{T,\alpha}(\mathbf{X};\mathbf{S})$
returns $\mathbf{X}^{(T)}$ through
\begin{equation}
    \mathbf{X}^{(t+1)}
    =
    (1-\alpha)\mathbf{S}\mathbf{X}^{(t)}
    +
    \alpha\mathbf{X}^{(0)},
    \qquad
    \mathbf{X}^{(0)}=\mathbf{X}.
    \label{eq:residual_propagation}
\end{equation}
When $\mathbf{S}=\hat{\mathbf{A}}$, we denote
$\operatorname{Prop}_{T,\alpha}
(\mathbf{X};\hat{\mathbf{A}})$ as
$\operatorname{Prop}_{T,\alpha}(\mathbf{X})$.
\end{definition}

For propagation on the original graph, namely
$\mathbf{S}=\hat{\mathbf{A}}$, the corresponding response
at graph frequency $\lambda$ is
\begin{equation}\small
    g_T(\lambda)
    =
    t_{\alpha}(\lambda)^T
    +
    \alpha
    \frac{1-t_{\alpha}(\lambda)^T}
         {1-t_{\alpha}(\lambda)},
    t_{\alpha}(\lambda)
    =
    (1-\alpha)(1-\lambda).
    \label{eq:residual_response}
\end{equation}

By construction, $g_T(0)=1$, so the zero-frequency
component is preserved.

\section{\ourmodel: The Proposed Solution}

% =========================================================
% Overview
% =========================================================
\subsection{Overview of the Proposed \ourmodel}

\begin{figure*}[t]
  \centering
  \includegraphics[width=1\linewidth]{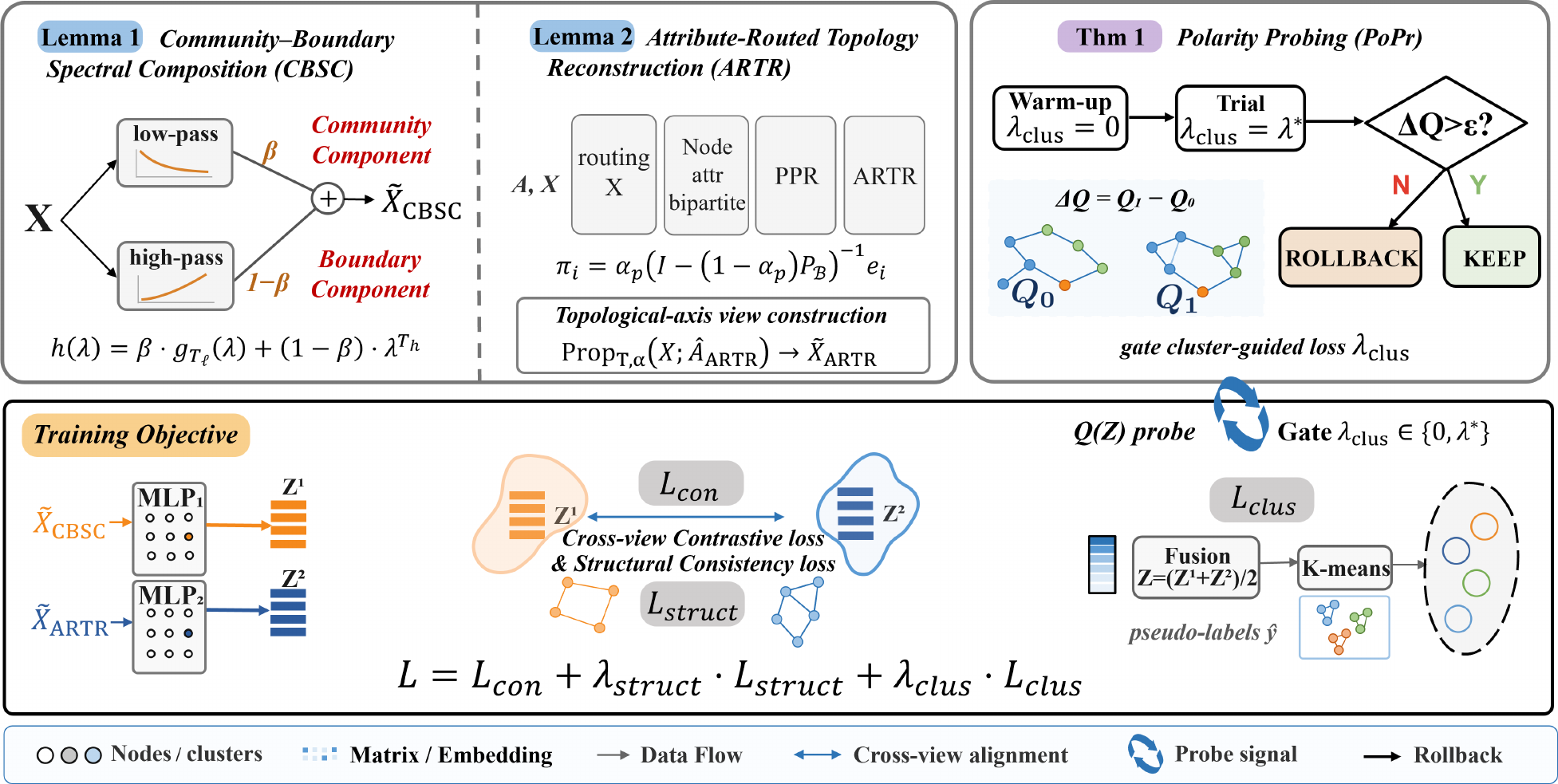}
  \caption{Overview of \ourmodel. CBSC and ARTR construct views along the
spectral and topological axes, optimized by cross-view contrastive and
structural consistency losses. PoPr retains or rolls back guidance after
a label-free trial.}
  \label{fig:framework}
\end{figure*}

As illustrated in Figure~\ref{fig:framework}, DUET constructs a spectral-axis view with CBSC to balance community and boundary signals. ARTR supplies a complementary topological-axis view by reconstructing attribute-consistent connectivity before propagating the original attributes. Two MLP encoders with unshared parameters map the precomputed views to
$\mathbf{Z}^{(1)}$ and $\mathbf{Z}^{(2)}$; the resulting
representations are trained with the objectives detailed below. After warm-up, PoPr uses a label-free trial to retain or roll back the cluster-guided objective; at inference, DUET averages the two representations and applies $K$-means to obtain $C$ clusters. 

% =========================================================
% Hybrid Frequency Augmentation
% =========================================================
\subsection{Community--Boundary Spectral Composition}
The spectral-axis view should preserve smooth community evidence while retaining sensitivity to boundary variations; using two residual low-pass views can instead produce similar spectral responses and weak complementarity. CBSC thus combines residual propagation for low-frequency community consensus with a Laplacian branch for non-smooth boundary signals, without changing the encoder architecture.

\begin{definition}[CBSC]
\label{def:cbsc}
Let $\beta\in(0,1)$ denote the composition coefficient, and let
$T_{\ell},T_h\in\mathbb{N}_{+}$ be the orders of the community and
boundary components, respectively. The spectral-axis input is 
\begin{equation}
\tilde{X}_{\mathrm{CBSC}}
=
\beta\,
\underbrace{\operatorname{Prop}_{T_{\ell},\alpha}(X)}_{
\text{community component}}
+
(1-\beta)\,
\underbrace{\hat{L}^{T_h}X}_{
\substack{\text{boundary-sensitive}\\ \text{component}}}.
\label{eq:cbsc}
\end{equation}

Accordingly, its spectral response is defined as 
\begin{equation}
h(\lambda)
=
\beta g_{T_{\ell}}(\lambda)
+
(1-\beta)\lambda^{T_h}.
\label{eq:cbsc_response}
\end{equation}
\end{definition}

The residual branch retains smooth community signals, whereas the Laplacian branch injects non-zero-frequency, boundary-sensitive variations. The coefficient $\beta$ controls their input-level balance without additional frequency-specific encoders or trainable graph filters.

\textit{Detailed proofs of the following lemmas and theorems are provided in Section~B of our full paper.}

\begin{lemma}(\textbf{DC-Normalized Frequency Gain})\label{lem:cbsc}
Let $\lambda_{\max}$ be the largest eigenvalue of $\hat{L}$ and
$\Delta(\lambda)=h(\lambda)/h(0)
-g_{T_\ell}(\lambda)/g_{T_\ell}(0)$.
For any $\beta\in(0,1)$ and $T_h\geq1$, we have 
$h(0)=\beta$ and
$\Delta(\lambda)=\frac{1-\beta}{\beta}\lambda^{T_h}>0$
for $\lambda\in(0,\lambda_{\max}]$.
Moreover, $\Delta$ increases with $\lambda$, decreases with $\beta$,
and attains its maximum
$\frac{1-\beta}{\beta}\lambda_{\max}^{T_h}$
at $\lambda=\lambda_{\max}$, where $\lambda_{\max}<2$
because $\hat{A}$ includes self-loops.
\end{lemma}

Thus, CBSC introduces controllable non-zero-frequency gain without
altering node reachability, motivating ARTR.

% =========================================================
% Attribute-Informed Topology
% =========================================================
\subsection{Attribute-Routed Topology Reconstruction}

Since CBSC changes spectral content but not connectivity, the following proposed Attribute-Routed Topology Reconstruction (ARTR) 
introduces attribute-mediated routes~\cite{liu2025coata,lin2026dualgcn}: smoothed attributes determine a
reconstructed topology, on which the original attributes are propagated.

\begin{definition}[ARTR]
\label{def:attribute_routing}
\label{def:artr}
Let $A_{\mathrm r}$ be the additively symmetrized input adjacency. After adding
self-loops to this original node--node graph, we define
$
D_{\mathrm r}
=
\operatorname{diag}((A_{\mathrm r}+I)\mathbf{1})$ and 
$\hat{A}_{\mathrm r}
=
D_{\mathrm r}^{-1/2}
(A_{\mathrm r}+I)
D_{\mathrm r}^{-1/2}.$
The routing attributes are then obtained as
$\bar{X}=\operatorname{Prop}_{T_{\mathrm r},\alpha_{\mathrm r}}
(X;\hat{A}_{\mathrm r})$.
After removing globally zero attribute dimensions, let
$\mathcal{A}$ denote the retained attribute-state set. We construct
a weighted bipartite graph
$\mathcal{B}=(\mathcal{V}\cup\mathcal{A},\mathcal{E}_B,W)$,
where $W_{im}=\bar{X}_{im}$ if $\bar{X}_{im}>\theta$ and
$W_{im}=0$ otherwise.
Let $P_{\mathcal B}$ be the column-stochastic transition matrix on its
positive-degree node and attribute states, denoted by
$V_+$ and $\mathcal{A}_+$. For $v_i\in V_+$, its personalized diffusion vector is

\begin{equation}
\small
\pi_i
=
\alpha_p\left(I-(1-\alpha_p)P_{\mathcal B}\right)^{-1}e_i
=
\alpha_p\sum_{t=0}^{\infty}(1-\alpha_p)^tP_{\mathcal B}^{t}e_i .
\label{eq:ppr}
\end{equation}
Let $\mathcal{T}_i$ denote the non-self nodes among its top-$\kappa$
scores, with $\mathcal{T}_i=\varnothing$ for inactive sources. We
symmetrize these potentially nonreciprocal selections as
\begin{equation}
(A_{\mathrm{ARTR}})_{ij}
=
\max\{\mathbf{1}[j\in\mathcal{T}_i],
       \mathbf{1}[i\in\mathcal{T}_j]\}.
\label{eq:artr_adjacency}
\end{equation}
\end{definition}

We use union rather than mutual top-$\kappa$ symmetrization, so an undirected
edge is retained whenever either endpoint selects it. The retained support is binarized
to avoid transferring dataset-dependent PPR score scales to subsequent
propagation. Detailed preprocessing is
provided in Section~E of our full paper.

\begin{lemma}[Attribute-Routed Diffusion Characterization]
\label{lem:artr}
Write
$P_{\mathcal B}=\left[\begin{smallmatrix}0&C\\R&0\end{smallmatrix}\right]$
and $M=CR$. For every active source,
$\pi_i(j)=\alpha_p\sum_{k\geq0}(1-\alpha_p)^{2k}(M^k)_{ji}$.
Moreover,
$\pi_i|_{V_+}=(2-\alpha_p)^{-1}\rho_i$, where $\rho_i$ is PPR on
$M$ with restart $\alpha_p(2-\alpha_p)$; hence their top-$\kappa$
rankings coincide. If $\operatorname{dist}_G(v_i,v_j)>T$ but a
positive-weight even-length path connects them in $\mathcal B$, then
$(\hat{A}^{T})_{ij}=0<\pi_i(j)$.
\end{lemma}

After union symmetrization via Eq.~\eqref{eq:artr_adjacency}, we add
self-loops to the reconstructed adjacency $A_{\mathrm{ARTR}}$, obtaining
$\tilde{A}_{\mathrm{ARTR}}=A_{\mathrm{ARTR}}+I$ with degree matrix
$D_{\mathrm{ARTR}}
=\operatorname{diag}(\tilde{A}_{\mathrm{ARTR}}\mathbf{1})$.
Normalization and propagation then give
$\hat{A}_{\mathrm{ARTR}}=
D_{\mathrm{ARTR}}^{-1/2}
\tilde{A}_{\mathrm{ARTR}}
D_{\mathrm{ARTR}}^{-1/2}$ and
$\tilde{X}_{\mathrm{ARTR}}=
\operatorname{Prop}_{T,\alpha}
(X;\hat{A}_{\mathrm{ARTR}})$.
Self-loops and normalization act on $A_{\mathrm{ARTR}}$, not
$P_{\mathcal B}$: the routing attributes $\bar{X}$ fix connectivity,
while propagating $X$ avoids a second smoothing step.
Thus, CBSC changes spectral content and ARTR the routes.

\noindent\textbf{Precomputation complexity.}
Routing propagation and attribute thresholding cost
$\mathcal{O}(T_r|E|F)$ and $\mathcal{O}(NF)$.
Thresholding by $\theta$ keeps $\mathcal{B}$ at $\mathrm{nnz}(\bar{X})$
edges, so a higher attribute dimension enlarges $\mathcal{A}$ rather
than densifying $\mathcal{B}$. Truncated forward push realizes
Eq.~(\ref{eq:ppr}) without materializing any $N\times N$ matrix, and the
union-symmetrized top-$\kappa$ graph has at most $2N\kappa$ off-diagonal
entries, bounding peak memory by
$\mathcal{O}(\mathrm{nnz}(\bar{X})+N\kappa)$.
All preprocessing is one-time and training involves only MLP encoders~\cite{yu2024gsdgnn},
so the per-epoch cost is independent of $|E|$; solver parameters and
empirical profiles are provided in Section~E of our full paper.
% =========================================================
% Training Objective
% =========================================================
\subsection{Training Objective}

Following~\cite{liu2023scgc}, after $\ell_2$ normalization we use
$s^{\tau}_{ij}(U,V)=\exp(u_i^{\top}v_j/\tau)$, where $u_i$ and $v_j$
are the corresponding rows of $U$ and $V$.  For positive- and candidate-set collections
$\mathcal{P}=\{\mathcal{P}_i\}_{i=1}^{N}$ and
$\mathcal{C}=\{\mathcal{C}_i\}_{i=1}^{N}$ satisfying
$\mathcal{P}_i\subseteq\mathcal{C}_i$, let
$\mathcal{S}_{\mathcal{P}}=\{i:|\mathcal{P}_i|>0\}$. The unified
row-wise InfoNCE loss is 
\begin{equation}
\small
\mathcal{R}_{\tau}(U,V;\mathcal{P},\mathcal{C})
=
-\frac{\sum_{i\in\mathcal{S}_{\mathcal{P}}}
\log
\frac{
|\mathcal{P}_i|^{-1}
\sum_{j\in\mathcal{P}_i}s_{ij}^{\tau}(U,V)
}{
\sum_{j\in\mathcal{C}_i}s_{ij}^{\tau}(U,V)
}}{|\mathcal{S}_{\mathcal{P}}|}.
\label{eq:row_infonce}
\end{equation}
Let
$\mathcal{N}_i=\{j:\hat{A}_{ij}>0\}$ be the self-loop neighborhood
of $v_i$ in the normalized original graph, and let
$\mathcal{N}_i^{-}=\mathcal{N}_i\setminus\{i\}$. We further define
$\mathcal{I}_i=\{1,\ldots,N\}$ and
$\mathcal{I}_i^{-}=\mathcal{I}_i\setminus\{i\}$.

\noindent\textbf{Cross-view contrastive loss.}
Using the original self-loop neighborhoods as positive sets, the
cross-view loss is
\begin{equation}
\small
\mathcal{L}_{\mathrm{con}}
=
\frac{1}{2}
\sum_{(u,v)\in\{(1,2),(2,1)\}}
\mathcal{R}_{\tau_c}
\!\left(
Z^{(u)},Z^{(v)};
\mathcal{N},\mathcal{I}
\right).
\label{eq:l_con}
\end{equation}
Since $\mathcal{N}_i$ contains $i$, this term aligns each node with
itself and its original-graph neighbors across views.

\noindent\textbf{Structural consistency loss.}
Using the self-excluded neighborhoods, the in-view structural loss is
\begin{equation}
\mathcal{L}_{\mathrm{struct}}
=
\frac{1}{2}
\sum_{v\in\{1,2\}}
\mathcal{R}_{\tau_s}
\!\left(
Z^{(v)},Z^{(v)};
\mathcal{N}^{-},\mathcal{I}^{-}
\right).
\label{eq:l_struct}
\end{equation}
It anchors each view to nontrivial
original-graph topology.

\noindent\textbf{Cluster-guided loss.}
Following pseudo-label-based graph clustering
methods~\cite{yang2023ccgc,zhao2021gdcl,liu2023hsan}, we periodically
run $K$-means on the detached fused embedding
$Z=(Z^{(1)}+Z^{(2)})/2$ to obtain assignments $\hat{y}_i$ and centers
$\{\mu_c\}_{c=1}^{C}$. The assignments are fixed between updates, with
no gradients through $K$-means. To reduce pseudo-label noise, $\mathcal{S}$ retains the
$\lceil pN\rceil$ nodes nearest their assigned centers
($p\in(0,1]$) and defines
\begin{equation}
\small
\mathcal{P}^{\mathrm{clus}}_i =
\begin{cases}
\{\, j : \hat{y}_j = \hat{y}_i \,\}, & v_i \in \mathcal{S}, \\
\emptyset, & \text{otherwise}.
\end{cases}
\label{eq:p_clus}
\end{equation}
Anchors with $\mathcal{P}_i^{\text{clus}}=\emptyset$ are excluded by $\mathcal{S}_\mathcal{P}$ in Eq. (7).
The cluster-guided term is instantiated in the same row-wise form as
Eq.~\eqref{eq:row_infonce}, symmetrized across the two views:

\begin{equation}
\small
\mathcal{L}_{\mathrm{clus}}
=
\frac{1}{2}
\sum_{(u,v)\in\{(1,2),(2,1)\}}
\mathcal{R}_{\tau_g}
\!\left(
Z^{(u)},Z^{(v)};
\mathcal{P}^{\mathrm{clus}},\mathcal{I}
\right).
\label{eq:l_clus}
\end{equation}

\noindent\textbf{Overall objective.}
DUET minimizes
\begin{equation}
\mathcal{L}
=
\mathcal{L}_{\mathrm{con}}
+\lambda_{\mathrm{struct}}\mathcal{L}_{\mathrm{struct}}
+\lambda_{\mathrm{clus}}\mathcal{L}_{\mathrm{clus}}.
\label{eq:overall_objective}
\end{equation}
Here, $\mathcal{L}_{\mathrm{con}}$ has unit weight,
$\lambda_{\mathrm{struct}}\geq0$ controls original-graph structural
consistency, and
$\lambda_{\mathrm{clus}}\in\{0,\lambda^{\ast}\}$, where
$\lambda^{\ast}>0$ is the fixed PoPr trial weight. 
% =========================================================
% Polarity Probing
% =========================================================
\subsection{Polarity Probing}
Lacking labeled validation, PoPr judges cluster supervision by a
short label-free trial. For dataset $\mathcal{D}$ and a fixed
backbone, its polarity is $\rho(\mathcal{D})=
\operatorname{ACC}(\lambda_{\mathrm{clus}}=\lambda^{\ast})
-\operatorname{ACC}(\lambda_{\mathrm{clus}}=0)$, all other
hyperparameters fixed; this label-dependent quantity characterizes
PLP but is unused by PoPr. We fix $\lambda^{\ast}$ since no
dataset-specific $\lambda_{\mathrm{clus}}$ is selectable without
labels~\cite{locatello2019challenging}. PoPr instead uses the
label-free silhouette coefficient~\cite{rousseeuw1987silhouette}, a
standard internal index for label-free model
selection~\cite{cao2020s3vdc}.

\begin{definition}[Silhouette Probe]
\label{def:probe}
Let $Z=(Z^{(1)}+Z^{(2)})/2$ be the fused embedding, and let
$\hat{y}$ be the $K$-means assignment on $Z$. The probe value is
\begin{equation}
\small
Q(Z)
=
\frac{1}{N}
\sum_{i=1}^{N}
\frac{b(i)-a(i)}{\max\{a(i),b(i)\}}
\in[-1,1],
\label{eq:silhouette}
\end{equation}
where $a(i)$ and $b(i)$ are the mean intra-cluster distance and the
smallest mean distance to another cluster, respectively. PoPr records
$Q_0$ before and $Q_1$ after the trial and uses
$\Delta Q=Q_1-Q_0$ as its decision signal.
\end{definition}
Note that $\Delta Q > 0$ on all five datasets (Figure~\ref{fig:popr_reliability}(a)):
guidance always tightens the current partition, but when early
pseudo-labels are unreliable, as on the dense, size-imbalanced AMAP,
this tightening consolidates label noise rather than true boundaries.

\noindent\textbf{Probe-then-decide procedure.}
After $T_{\mathrm{warm}}$ epochs with
$\lambda_{\mathrm{clus}}=0$, DUET updates the pseudo-labels, evaluates
$Q_0$, and checkpoints the model, optimizer, and pseudo-label states. It
then runs $T_{\mathrm{trial}}$ epochs with
$\lambda_{\mathrm{clus}}=\lambda^{\ast}$ and evaluates $Q_1$. PoPr
retains the trial state if $\Delta Q>\epsilon$; otherwise, it restores
the checkpoint and resumes with $\lambda_{\mathrm{clus}}=0$. Training
continues until epoch $T$ or early stopping, while the trial epochs remain
in the global budget. Full pseudocode is provided in Section~E of our full paper.
% \begin{algorithm}[t]\small
% \caption{Polarity Probing (PoPr)}
% \label{alg:popr}
% \begin{algorithmic}[1]
% \Require Graph $G$; model $M_{\theta}$; warm-up length
% $T_{\mathrm{warm}}$; trial length $T_{\mathrm{trial}}$; probe weight
% $\lambda^{\ast}$; threshold $\epsilon$; maximum epoch $T$.
% \Ensure Trained model $M_{\theta}$.
% \State Initialize the global epoch counter $e\gets0$
% \State Train with $\lambda_{\mathrm{clus}}=0$ until
% $e=T_{\mathrm{warm}}$, increasing $e$ after each epoch
% \State Generate pseudo-labels and compute
% $Q_0\gets Q(Z)$
% \State Checkpoint the model, optimizer, and pseudo-label states as
% $\mathcal{H}_0$
% \State Train with $\lambda_{\mathrm{clus}}=\lambda^{\ast}$ for
% $T_{\mathrm{trial}}$ epochs while increasing $e$
% \State Compute $Q_1\gets Q(Z)$
% \If{$Q_1-Q_0>\epsilon$}
%     \State Set $\lambda_{\mathrm{clus}}\gets\lambda^{\ast}$
%     \Comment{KEEP}
% \Else
%     \State Restore the training state from $\mathcal{H}_0$
%     \State Keep the current value of $e$
%     \State Set $\lambda_{\mathrm{clus}}\gets0$
%     \Comment{ROLLBACK}
% \EndIf
% \State Continue training until $e=T$ or early stopping is triggered
% \State \Return $M_{\theta}$
% \end{algorithmic}
% \end{algorithm}

\begin{theorem}[Gap-Calibrated Decision Robustness]
\label{thm:soundness}
For a fixed backbone and cluster-guided objective, let
$r_{(1)}\leq\cdots\leq r_{(m)}$ be probe responses from a
target-disjoint calibration collection, and define
\begin{equation}
    \begin{aligned}
\small
j^\star
&=\arg\max_{1\leq j<m}
  \bigl(r_{(j+1)}-r_{(j)}\bigr),\\
G_{\mathrm{cal}}
&=r_{(j^\star+1)}-r_{(j^\star)},\qquad
\epsilon_{\mathrm{cal}}
=\frac{r_{(j^\star)}+r_{(j^\star+1)}}{2}.
\end{aligned}
\end{equation}
If the dominant-gap split agrees with the negative and positive polarity
of the calibration collection, then $\epsilon_{\mathrm{cal}}$ separates
all calibration responses and maximizes the worst-case margin
$G_{\mathrm{cal}}/2$. Moreover, for an unseen response $\Delta Q_t$
with polarity $y_t\in\{-1,+1\}$, if
$y_t(\Delta Q_t-\epsilon_{\mathrm{cal}})\geq\gamma>0$, then every perturbation
$\widetilde{\Delta Q}_{t}=\Delta Q_{t}+\xi$ with
$|\xi|<\gamma$ preserves the polarity-consistent decision.
\end{theorem}
Calibration uses only unlabeled responses; polarity labels verify
the stated separation retrospectively. Theorem~\ref{thm:soundness}
characterizes threshold and perturbation robustness conditional on this
separation, not a general correspondence between silhouette improvement
and downstream ACC. Thus, $\epsilon_{\mathrm{cal}}$ is
backbone-dependent and requires a stable calibration gap.

\noindent\textbf{Computational cost.}
PoPr adds two silhouette evaluations and one checkpoint, using all nodes
for $N\leq5000$ and a shared $2000$-node sample otherwise. Its measured
overhead is below $0.4\%$ on all datasets (Section~G of our full paper).

\section{Experimental Evaluation}
\label{sec:experiments}

\subsection{Experimental Setup}
\label{sec:exp-setup}
\begin{table}[t]
\centering
\small
\setlength{\tabcolsep}{3pt}
\renewcommand{\arraystretch}{0.9}
\begin{tabular}{lrrrr}
\toprule
Dataset & \#Nodes & \#Edges & \#Features & \#Clusters \\
\midrule
Cora     & 2{,}708 & 5{,}429   & 1{,}433 & 7 \\
CiteSeer & 3{,}327 & 4{,}732   & 3{,}703 & 6 \\
ACM      & 3{,}025 & 13{,}128  & 1{,}870 & 3 \\
DBLP     & 4{,}057 & 3{,}528   & 334     & 4 \\
AMAP     & 7{,}650 & 119{,}081 & 745     & 8 \\
\bottomrule
\end{tabular}
\caption{Statistics of datasets.}
\label{tab:datasets}
\end{table}

\begin{table*}[!t]
\centering
{\footnotesize
\setlength{\tabcolsep}{2pt}
\renewcommand{\arraystretch}{0.9}
\begin{tabular}{@{}llccccccccc@{}}

\toprule
Data & Met.
& DAEGC & DFCN & SDCN & DCRN & CCGC & S$^3$GC
& GraphLearner & THESAURUS & \textbf{DUET} \\
\midrule

\multirow{4}{*}{Cora}
& ACC & 70.43$\pm$0.36 & 36.33$\pm$0.49 & 64.27$\pm$4.87
& 69.93$\pm$0.47 & 73.88$\pm$1.20 & 73.43$\pm$0.57
& 74.91$\pm$1.78 & \underline{74.96}$\pm$2.04
& \textbf{75.95}$\pm$0.14 \\
& NMI & 52.89$\pm$0.69 & 19.36$\pm$0.87 & 47.39$\pm$3.49
& 45.13$\pm$0.16 & 56.45$\pm$1.04 & 57.72$\pm$0.43
& \underline{58.16}$\pm$0.83 & 57.63$\pm$2.66
& \textbf{59.49}$\pm$0.14 \\
& ARI & 49.63$\pm$0.43 & 4.67$\pm$2.10 & 39.72$\pm$5.53
& 33.15$\pm$0.14 & 52.51$\pm$1.89 & 52.49$\pm$1.06
& \underline{53.82}$\pm$2.25 & 53.80$\pm$2.93
& \textbf{56.43}$\pm$0.26 \\
& F1 & 68.27$\pm$0.57 & 26.16$\pm$0.50 & 57.88$\pm$6.99
& 49.50$\pm$0.47 & 70.98$\pm$2.79 & 71.62$\pm$0.41
& \underline{73.33}$\pm$1.86 & 73.23$\pm$1.90
& \textbf{74.13}$\pm$0.43 \\
\midrule

\multirow{4}{*}{CiteSeer}
& ACC & 64.54$\pm$1.39 & 69.50$\pm$0.20 & 65.96$\pm$0.31
& \textbf{70.86}$\pm$0.32 & 69.84$\pm$0.94 & 68.05$\pm$0.34
& 70.12$\pm$0.36 & 70.41$\pm$0.81
& \underline{70.60}$\pm$0.03 \\
& NMI & 36.41$\pm$0.86 & 43.90$\pm$0.20 & 38.71$\pm$0.32
& \textbf{45.86}$\pm$0.35 & 44.33$\pm$0.79 & 43.44$\pm$0.42
& 43.56$\pm$0.35 & \underline{45.60}$\pm$0.79
& 44.79$\pm$0.14 \\
& ARI & 37.78$\pm$1.24 & 45.50$\pm$0.30 & 40.17$\pm$0.43
& 45.88$\pm$0.06 & 45.68$\pm$1.80 & 44.13$\pm$0.50
& 44.85$\pm$0.69 & \underline{47.05}$\pm$0.97
& \textbf{47.54}$\pm$0.10 \\
& F1 & 62.20$\pm$1.32 & 64.30$\pm$0.20 & 63.62$\pm$0.24
& \underline{65.83}$\pm$0.21 & 62.71$\pm$2.06 & 63.80$\pm$0.35
& 65.01$\pm$0.39 & 65.54$\pm$0.61
& \textbf{66.65}$\pm$0.07 \\
\midrule

\multirow{4}{*}{ACM}
& ACC & 86.94$\pm$2.83 & 90.90$\pm$0.20 & 90.45$\pm$0.18
& 91.93$\pm$0.20 & 89.79$\pm$0.16 & 89.08$\pm$0.53
& 81.64$\pm$2.98 & \underline{92.52}$\pm$0.18
& \textbf{93.94}$\pm$0.03 \\
& NMI & 56.18$\pm$4.15 & 69.40$\pm$0.40 & 68.31$\pm$0.25
& 71.56$\pm$0.61 & 67.08$\pm$0.97 & 64.22$\pm$1.10
& 48.56$\pm$5.62 & \underline{73.26}$\pm$0.27
& \textbf{77.52}$\pm$0.09 \\
& ARI & 59.35$\pm$3.89 & 74.90$\pm$0.40 & 73.91$\pm$0.40
& 77.56$\pm$0.52 & 72.83$\pm$1.27 & 70.32$\pm$1.29
& 53.38$\pm$6.44 & \underline{79.06}$\pm$0.45
& \textbf{82.82}$\pm$0.07 \\
& F1 & 87.07$\pm$2.79 & 90.80$\pm$0.20 & 90.42$\pm$0.19
& 91.94$\pm$0.20 & 89.89$\pm$0.58 & 89.08$\pm$0.53
& 81.49$\pm$3.06 & \underline{92.54}$\pm$0.18
& \textbf{93.95}$\pm$0.03 \\
\midrule

\multirow{4}{*}{DBLP}
& ACC & 62.05$\pm$0.48 & 76.00$\pm$0.80 & 68.05$\pm$1.81
& 79.66$\pm$0.25 & 66.82$\pm$1.45 & 76.89$\pm$0.99
& 72.98$\pm$1.45 & \underline{81.76}$\pm$0.38
& \textbf{82.23}$\pm$0.03 \\
& NMI & 32.49$\pm$0.45 & 43.70$\pm$1.00 & 39.50$\pm$1.34
& 48.95$\pm$0.44 & 38.05$\pm$1.40 & 44.74$\pm$0.53
& 41.10$\pm$1.02 & \underline{52.47}$\pm$0.79
& \textbf{53.09}$\pm$0.08 \\
& ARI & 21.03$\pm$0.52 & 47.00$\pm$1.50 & 39.15$\pm$2.01
& 53.60$\pm$0.46 & 35.42$\pm$1.82 & 49.14$\pm$0.67
& 40.23$\pm$1.90 & \underline{58.39}$\pm$0.83
& \textbf{58.95}$\pm$0.07 \\
& F1 & 61.75$\pm$0.67 & 75.70$\pm$0.80 & 67.71$\pm$1.51
& 79.28$\pm$0.26 & 66.60$\pm$1.50 & 76.47$\pm$0.25
& 72.99$\pm$0.84 & \underline{81.23}$\pm$0.36
& \textbf{81.86}$\pm$0.04 \\
\midrule

\multirow{4}{*}{AMAP}
& ACC & 76.44$\pm$0.01 & 76.88$\pm$0.80 & 53.44$\pm$0.81
& 79.94$\pm$0.13 & 77.25$\pm$0.41 & 74.99$\pm$3.24
& 77.24$\pm$0.87 & \underline{80.13}$\pm$0.67
& \textbf{80.44}$\pm$0.05 \\
& NMI & 65.57$\pm$0.03 & 69.21$\pm$1.00 & 44.85$\pm$0.83
& \textbf{73.70}$\pm$0.24 & 67.44$\pm$0.48 & 67.42$\pm$1.60
& 67.12$\pm$0.92 & \underline{71.12}$\pm$1.56
& 69.40$\pm$0.07 \\
& ARI & 59.39$\pm$0.02 & 58.98$\pm$0.84 & 31.21$\pm$1.23
& \underline{63.69}$\pm$0.20 & 57.99$\pm$0.66 & 57.65$\pm$2.54
& 58.14$\pm$0.82 & \textbf{64.46}$\pm$2.03
& 60.93$\pm$0.06 \\
& F1 & 69.97$\pm$0.02 & 71.58$\pm$0.31 & 50.66$\pm$1.49
& 73.82$\pm$0.12 & 72.18$\pm$0.57 & 71.22$\pm$4.65
& 73.02$\pm$2.34 & \underline{74.90}$\pm$0.95
& \textbf{79.24}$\pm$0.06 \\
\midrule

\multicolumn{2}{c}{\textbf{Avg.Rank}$\downarrow$}
& 7.75 & 5.70 & 7.20 & 3.55 & 5.80 & 5.85
& 5.55 & \underline{2.25} & \textbf{1.35} \\
\bottomrule
\end{tabular}
}
\caption{Clustering results (\%, mean$\pm$std); best/second-best are
bold/underlined, and Avg.Rank is over $20$ dataset--metric pairs.}
\label{tab:main_results}
\end{table*}
\begin{figure*}[t]
  \centering
  \includegraphics[
  width=1\textwidth,
  trim=2.8 2.8 2.8 2.8,
  clip
]{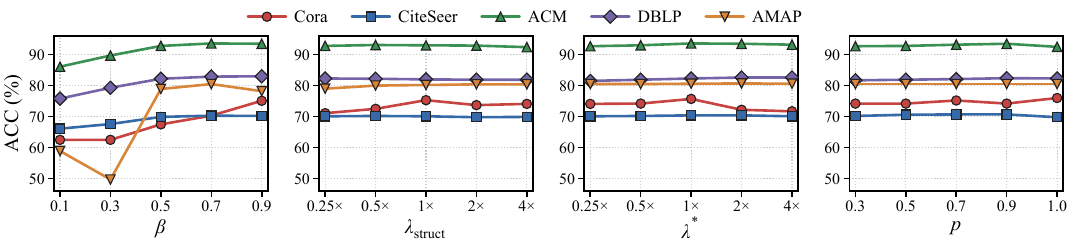}
  \caption{Hyperparameter sensitivity of \ourmodel.
``1x'' marks the dataset defaults, which generally lie in stable regions.}
  \label{fig:sens}
\end{figure*}

\noindent\textbf{Datasets.}~~
We evaluate the proposed \ourmodel  \ on five widely used attributed graph clustering datasets \cite{liu2022dcrn,devvrit2022s3gc,deng2025thesaurus,yang2024graphlearner} from three domains (Table \ref{tab:datasets}): citation networks (Cora and CiteSeer),
paper/author networks (ACM and DBLP), and  a co-purchase network
Amazon-Photo (AMAP).

\noindent\textbf{Baselines.}
We compare \ourmodel~with eight baselines: (i) generative methods
DAEGC~\cite{wang2019daegc}, SDCN~\cite{bo2020sdcn}, and DFCN~\cite{tu2021dfcn}; (ii) contrastive
methods DCRN~\cite{liu2022dcrn} and CCGC~\cite{yang2023ccgc}; and (iii) S$^3$GC~\cite{devvrit2022s3gc}, GraphLearner~\cite{yang2024graphlearner}, and
THESAURUS~\cite{deng2025thesaurus}.

\stitle{Metrics and Parameters.}
Clustering quality is measured by ACC, NMI, ARI, and F1~\citep{liu2022survey}.
Reproduced results are averaged over five seeds; quoted results follow their
sources. Baselines use official settings when available, otherwise tuned as
suggested.
\ourmodel~uses Adam and two unshared one-layer MLPs, each with a linear map,
ELU, and $\ell_2$ normalization. In the main
experiments, we use $T_{\mathrm{trial}}=30$, $\lambda^*=1.0$,
and a shared threshold $\epsilon=0.17$ across datasets.

\subsection{Overall Performance Comparison}
\label{sec:exp-main}
Table~\ref{tab:main_results} reports the main comparison. DUET ranks
first on 16 of 20 dataset--metric pairs and achieves the best Avg.Rank of
1.35, ahead of THESAURUS (2.25), with std at most 0.43. It leads all four
metrics on Cora, ACM, and DBLP, including improvements of 4.26\% in NMI and
3.76\% in ARI over the strongest baseline on ACM, in line with our dual-axis
design. On CiteSeer and AMAP, DUET obtains the best ARI/F1 and ACC/F1
respectively, including a 4.34\% F1 gain on AMAP, while trailing DCRN on
CiteSeer ACC/NMI and AMAP NMI, and THESAURUS on AMAP ARI. DCRN's
decorrelation objective and THESAURUS's size-balanced coupling may align
more directly with NMI and ARI on dense AMAP, where PoPr also rolls back
guidance to avoid the 6.36\% degradation; on ACM, DUET's NMI/ARI gains
exceed eight times either method's std.

\begin{table}[!t]
\centering
\small
\setlength{\tabcolsep}{3.8pt}
\renewcommand{\arraystretch}{0.88}
\begin{tabular}{lcccccc}
\toprule
 & Cora & CiteSeer & ACM & DBLP & AMAP & Avg. \\
\midrule
Full DUET
 & 75.95 & 70.60 & 93.94 & 82.23 & 80.44 & \textbf{80.63} \\
\midrule
\,w/o CBSC
 & 76.37 & 70.13 & 93.57 & 82.53 & 76.96 & 79.91 \\
\,w/o ARTR
 & 76.19 & 70.16 & 93.09 & 82.27 & 78.16 & 79.97 \\
\,w/o $\mathcal{L}_{\mathrm{struct}}$
 & 71.42 & 70.18 & 93.80 & 82.37 & 75.25 & 78.60 \\
\,w/o $\mathcal{L}_{\mathrm{clus}}$
 & 75.97 & 70.10 & 92.92 & 80.68 & 80.40 & 80.01 \\
\bottomrule
\end{tabular}
\caption{Ablation study. %Five-seed mean ACC (\%) for component ablations;
Avg. is the
five-dataset mean.}
\label{tab:ablation}
\end{table}

\subsection{Ablation Study}
\label{sec:exp-ablation}

\begin{figure*}[!t]
    \centering
    \includegraphics[width=0.8946\textwidth]{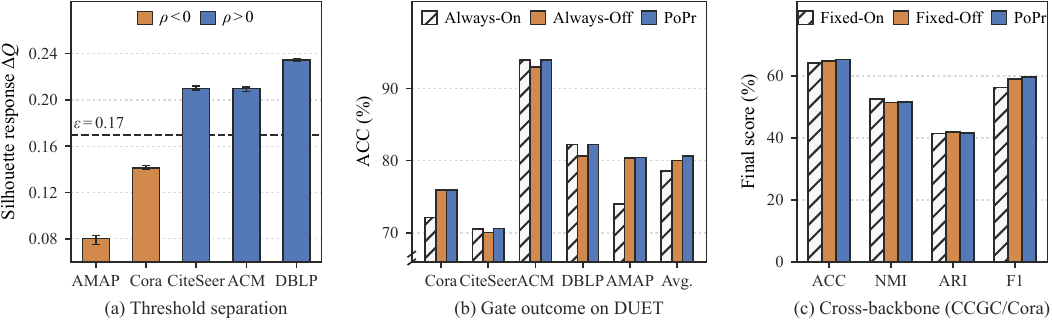}
    \caption{Polarity probing analysis across (a) threshold separation, (b) gate outcome on
DUET, and (c) CCGC/Cora transfer.%; the results support calibration-aware reuse.
}
    \label{fig:popr_reliability}
\end{figure*}

Table~\ref{tab:ablation} reports ACC after individually removing each major
component. The variant \emph{w/o CBSC} replaces the spectral-axis input with a
pure residual low-pass view ($\beta=1$), \emph{w/o ARTR} propagates the same
attributes on the original graph instead of the reconstructed one, and
\emph{w/o $\mathcal{L}_{\mathrm{struct}}$} and
\emph{w/o $\mathcal{L}_{\mathrm{clus}}$} remove the corresponding loss terms
while keeping both views unchanged. Results under NMI, ARI, and F1 show similar
trends and are provided in Section~G of our full paper. We make three
observations. (1) The two view axes are complementary rather than redundant.
Since each ablated variant still performs dual-view contrast, its gap to the
full model measures the marginal value of the second differentiation direction.
Dropping CBSC or ARTR lowers the average ACC by $0.72\%$ and $0.66\%$, both exceeding the largest standard
deviation of \ourmodel~($0.43$), with the largest drops on the dense
AMAP ($3.48\%$ and $2.28\%$). The two costs are also asymmetric, since retaining both axes never trails the best single-axis variant by more
than $0.42\%$ on any dataset, whereas discarding an axis costs up to
$3.48\%$.
(2) Structural anchoring acts as the backbone rather than a competing
component. Removing $\mathcal{L}_{\mathrm{struct}}$ breaks the anchoring
of both views at once and causes the largest average drop of $2.03\%$,
reaching $4.53\%$ on Cora and $5.19\%$ on AMAP, whereas a single-axis
ablation leaves this anchoring intact; the two magnitudes are thus
measured at different levels and are not directly comparable.
(3) Cluster guidance helps only under positive polarity.
Removing $\mathcal{L}_{\mathrm{clus}}$ reduces ACC on CiteSeer, ACM,
and DBLP by $0.50\%$, $1.02\%$, and $1.55\%$, respectively, but has
negligible effects on Cora and AMAP because PoPr rolls it back.

\subsection{Hyperparameter Sensitivity}
\label{sec:exp-sensitivity}

Figure~\ref{fig:sens} reports ACC sensitivity to four hyperparameters.
Performance is generally strongest for $\beta \in [0.7, 0.9]$, while
$\beta = 0.3$ causes a sharp drop on AMAP that falls below the plotted
range. The effect of $\lambda_{\mathrm{struct}}$ is dataset-dependent, as $0.25\times$ lowers Cora by $4.7\%$, while CiteSeer, ACM, and DBLP
remain stable; ACM declines at $4\times$ under excessive
structural anchoring. The effects of $\lambda^{\ast}$ and $p$ follow
polarity: AMAP is invariant after PoPr rollback, whereas
positive-polarity datasets favor moderate $\lambda^{\ast}$ and
$p\approx0.9$.

\subsection{Polarity Probing Analysis}
\label{sec:exp-popr}

Figure~\ref{fig:popr_reliability} summarizes PoPr reliability:
(1) Accurate and stable gate selection.
Across five datasets and five seeds, PoPr matches the retrospectively
better ACC gate in all 25 runs. The largest rollback response
($0.1433$) remains below the smallest keep response ($0.2074$), placing
$\epsilon=0.17$ inside the empirical gap. PoPr achieves the highest
average ACC ($80.63\%$) and remains within $0.05\%$ of the better fixed
gate on every dataset. (2) Target-excluded threshold transfer.
For each held-out dataset, the threshold is reconstructed from the other
four without target information or polarity labels. Thresholds of
$0.1451$--$0.1760$ preserve all 25 decisions; the smallest target
margin is $0.0018$ on Cora. (3) Preliminary cross-backbone applicability. After calibration on a
held-out CCGC run, PoPr selects the better ACC branch in $7/10$ seeds,
exceeding the better fixed alternative by $0.48\%/0.70\%$ in mean ACC/F1. NMI
and ARI remain between the fixed strategies, supporting backbone-specific
calibration rather than a universal threshold.

% \begin{table}[t]
% \centering
% \small
% \setlength{\tabcolsep}{5pt}
% \renewcommand{\arraystretch}{1.1}
% \begin{tabular}{lccccc}
% \toprule
% Variant & Cora & CiteSeer & ACM & DBLP & AMAP \\
% \midrule
% Full DUET
%  & 75.95 & 70.60 & 93.94 & 82.23 & 80.44 \\
% \midrule
% \,w/o HFA
%  & 76.37 & 70.13 & 93.57 & 82.53 & 76.96 \\
% \,w/o AIT
%  & 76.19 & 70.16 & 93.09 & 82.27 & 78.16 \\
% \,w/o $\mathcal{L}_{\mathrm{struct}}$
%  & 71.42 & 70.18 & 93.80 & 82.37 & 75.25 \\
% \,w/o $\mathcal{L}_{\mathrm{clus}}$
%  & 75.97 & 70.10 & 92.92 & 80.68 & 80.40 \\
% \bottomrule
% \end{tabular}
% \caption{Ablation study (ACC \%) on five datasets. Each row removes one
% component from the full DUET model.}
% \label{tab:ablation}
% \end{table}

% \subsection{Other Experiments}
% The Supplementary Material provides dataset-specific ablations,
% four-metric $\beta$ sensitivity, AMAP $t$-SNE results, computational
% profiles, and implementation details.%后面根据你的supp的情况来说明加了那些实验
\section{Conclusion}
\label{sec:conclusion}
In this paper, we propose \ourmodel, a dual-axis contrastive graph
clustering framework that targets View Homogenization and PLP.
DUET integrates complementary spectral and topological views and employs a label‑free PoPr trial that dynamically retains or rolls back cluster guidance. Against eight baselines, DUET achieves the best overall performance
on five benchmarks, while PoPr matches the best fixed gate for every
dataset and seed with less than $0.4\%$ overhead. %Broader graph regimes, backbones, and objectives remain future work.

\clearpage
% Supp.tex: appendix body, included from 00_main.tex via \input{Supp}
% Do NOT compile standalone (there is no documentclass / begin document here).
% Macros reused from 00_main.tex are re-sent here only where needed.
\renewcommand{\ourmodel}{\textsc{DUET}}
\providecommand{\cmk}{\ensuremath{\checkmark}}
\providecommand{\xmk}{\ensuremath{\times}}

\appendix
\setcounter{secnumdepth}{1}
\section{Appendix Content}
\label{app:content}

The supplementary material provides the complete theoretical,
methodological, and empirical support for the claims presented in the
main paper, which are organized as follows:

\begin{itemize}
    \item \textbf{Appendix B.} Complete statements and proofs of
    Lemmas~1--2 and Theorem~1 of the main paper, together with two
    additional corollaries (Corollaries~1--2) that are stated only in
    this supplement, and an interpretation of the PoPr.

    \item \textbf{Appendix C.} Additional spectral background underlying
    CBSC, including graph-frequency interpretation and the low- and
    high-pass properties of graph propagation.

    \item \textbf{Appendix D.} Extended related work on generative and contrastive
graph learning, spectral graph learning, and adaptive training, together with a
component-level comparison of view-construction designs and a detailed
delineation between ARTR and bipartite-PPR graph augmentation.

    \item \textbf{Appendix E.} Our methodological details, including
    propagation--encoding decoupling, the complete ARTR preprocessing
    pipeline, its precomputation profile, and the full PoPr training
    schedule.

    \item \textbf{Appendix F.} Complete implementation protocol and
    dataset-specific hyperparameters for reproducibility.

    \item \textbf{Appendix G.} Additional empirical experiments, including
    dataset-specific ablations, fixed-gating outcomes, seed-level
    reliability, leave-one-dataset-out threshold transfer, controlled
    cross-backbone evaluation, computational overhead, sensitivity to the
    CBSC composition coefficient, and qualitative visualization.
\end{itemize}

\section{Proofs of Theoretical Results}
\label{app:proofs}

We provide expanded statements and full proofs for Lemmas~1--2 and
Theorem~1 of the main paper. We additionally state and prove two
corollaries that do not appear in the main paper: Corollary~1
quantifies how fast two purely low-pass views converge to each other,
and Corollary~2 identifies the source of the affinity reconstructed by
ARTR.

\subsection{Expanded Statement and Proof of Lemma 1}
Let $\lambda_{\max}$ denote the largest eigenvalue of $\hat{L}$. Since
$\hat{A}$ includes self-loops, the graph has no bipartite connected
component, and therefore $\lambda_{\max}<2$ strictly. For any
$\beta\in(0,1)$ and $T_h\in\mathbb{N}^{+}$: (i) \emph{DC preservation}:
$h(0)=\beta>0$; (ii) \emph{uniform positive gain}:
$\Delta(\lambda)=\frac{1-\beta}{\beta}\lambda^{T_h}>0$ for all
$\lambda\in(0,\lambda_{\max}]$; (iii) \emph{frequency-ordered
amplification}: $\Delta(\lambda)$ is strictly increasing on
$(0,\lambda_{\max}]$ and attains its maximum
$\frac{1-\beta}{\beta}\lambda_{\max}^{T_h}$ at $\lambda=\lambda_{\max}$,
so the boundary-sensitive high-frequency end receives the largest boost;
(iv) \emph{controllability}: $\Delta(\lambda)$ is strictly decreasing in
$\beta$, with $\Delta\to0$ as $\beta\to1^{-}$; increasing $T_h$ strictly
decreases the gain for $\lambda\in(0,1)$ and, when $\lambda_{\max}>1$,
strictly increases it for $\lambda\in(1,\lambda_{\max}]$, concentrating
the amplification on the high-frequency band.
\begin{proof}
Since $t_\alpha(0)=1-\alpha$, Eq.~(2) of the main paper gives
$g_{T_\ell}(0)=(1-\alpha)^{T_\ell}+\alpha\frac{1-(1-\alpha)^{T_\ell}}
{1-(1-\alpha)}=1$, and thus
$h(0)=\beta g_{T_\ell}(0)+(1-\beta)\,0^{T_h}=\beta$, proving (i).
Dividing the CBSC response by $h(0)$ yields
$\frac{h(\lambda)}{h(0)}
=
g_{T_\ell}(\lambda)
+
\frac{1-\beta}{\beta}\lambda^{T_h};$ subtracting $g_{T_\ell}(\lambda)/g_{T_\ell}(0)
=g_{T_\ell}(\lambda)$ proves (ii). Claim (iii) follows from
$\Delta'(\lambda)=\frac{1-\beta}{\beta}T_h\lambda^{T_h-1}>0$ on
$(0,\lambda_{\max}]$. For (iv),
$\frac{\partial}{\partial\beta}\frac{1-\beta}{\beta}=-\beta^{-2}<0$ and
$\lambda^{T_h}$ is strictly decreasing (resp. increasing) in $T_h$ for
$\lambda\in(0,1)$ (resp. $\lambda\in(1,\lambda_{\max}]$).
\end{proof}
\subsection{Statement and Proof of Corollary 1}
\noindent\textbf{Corollary 1
(Convergence of Residual Low-Pass Views).}
Consider two views generated by the residual low-pass operator
with the same $\alpha$ and arbitrary orders
$T_1,T_2\geq T_{\min}$. Then, we have
\begin{equation}
\sup_{\lambda\in[0,2]}
\left|g_{T_1}(\lambda)-g_{T_2}(\lambda)\right|
\leq
\frac{2(1-\alpha)^{T_{\min}+1}}{\alpha}.
\label{eq:supp_lowpass_convergence}
\end{equation}
Moreover, we can obtain
\[
\lim_{T\to\infty}g_T(\lambda)
=
\frac{\alpha}{\alpha+(1-\alpha)\lambda},
\qquad \lambda\in[0,2].
\]
Hence, for fixed $\alpha$, the maximum spectral gap between
two purely low-pass views decays exponentially with
$T_{\min}$, whereas the CBSC gain
$\frac{1-\beta}{\beta}\lambda^{T_h}$ is independent of the
propagation depth and bounded away from zero on any band
$\lambda\geq\lambda_0>0$.
\begin{proof}
From the recurrence behind Eq.~(1) of the main paper, the response satisfies
$g_{T+1}(\lambda)-g_{T}(\lambda)
=t_\alpha(\lambda)^{T}\bigl(t_\alpha(\lambda)-1+\alpha\bigr)
=-\lambda(1-\alpha)\,t_\alpha(\lambda)^{T}$.
Telescoping from $T_2$ to $T_1$ and using
$|t_\alpha(\lambda)|=(1-\alpha)|1-\lambda|\le 1-\alpha$,
$1-|t_\alpha(\lambda)|\ge\alpha$, and $\lambda\le 2$ gives
$|g_{T_1}(\lambda)-g_{T_2}(\lambda)|
\le\lambda(1-\alpha)\frac{|t_\alpha(\lambda)|^{T_{\min}}}
{1-|t_\alpha(\lambda)|}
\le\frac{2(1-\alpha)^{T_{\min}+1}}{\alpha}$.
Since $|t_\alpha(\lambda)|<1$, letting $T\to\infty$ in Eq.~(2) of the main paper
yields $g_\infty(\lambda)=\alpha/(1-t_\alpha(\lambda))
=\alpha/(\alpha+(1-\alpha)\lambda)$.
\end{proof}
\subsection{Expanded Statement and Proof of Lemma 2}
For an active source node $v_i\in V_{+}$, order the active states of
$\mathcal{B}$ as $(V_{+},\mathcal{A}_{+})$ and write the
column-stochastic transition matrix in block form
$P_{\mathcal{B}}=\left[\begin{smallmatrix} 0 & C\\ R & 0 \end{smallmatrix}\right]$,
where $R_{mi}=W_{im}/d_i$, $C_{jm}=W_{jm}/d_m$,
$d_i=\sum_{m}W_{im}>0$, and $d_m=\sum_{j}W_{jm}>0$. Let $M=CR$
denote the induced attribute-routed transition matrix on $V_{+}$, i.e.,
$M_{ji}=\sum_{m}\frac{W_{jm}}{d_m}\frac{W_{im}}{d_i}$. Then:
(i) \emph{even-length aggregation:} for $v_j\in V_{+}$,
$\pi_i(j)=\alpha_p\sum_{k=0}^{\infty}(1-\alpha_p)^{2k}(M^{k})_{ji}$;
(ii) \emph{exact PPR equivalence:}
$\pi_i|_{V_{+}}=\frac{1}{2-\alpha_p}\,\bm{\rho}_i$, where $\bm{\rho}_i$
is the Personalized PageRank vector on $M$ seeded at $v_i$ with
effective restart probability
$\alpha_{\mathrm{eff}}=\alpha_p(2-\alpha_p)$; since $\mathcal{T}_i$ ranks node states, it
therefore coincides with the top-$\kappa$ PPR ranking over the
attribute-induced graph $M$, which is never explicitly materialized;
(iii) \emph{hop-unboundedness:} for any finite propagation order
$T$, if $\operatorname{dist}_G(v_i,v_j)>T$ but $v_i$ and $v_j$ are
connected by a positive-weight even-length path in $\mathcal{B}$, then
$(\hat{A}^{T})_{ij}=0$ while $\pi_i(j)>0$.
\begin{proof}
Because $P_{\mathcal{B}}$ is block anti-diagonal, odd powers have a
zero $V_{+}$--$V_{+}$ block and $(P_{\mathcal{B}}^{2k})_{V,V}=(CR)^k=M^k$.
Restricting the PPR Neumann expansion in the main paper to
node-side entries therefore retains only the even-order terms, which
proves (i).
For (ii), let $\gamma=(1-\alpha_p)^2$ and note that $M$ is
column-stochastic since
$\mathbf{1}^{\top}CR=\mathbf{1}^{\top}R=\mathbf{1}^{\top}$. Then
$\pi_i|_{V_{+}}=\alpha_p\sum_{k\ge 0}\gamma^{k}M^{k}e_i
=\frac{\alpha_p}{1-\gamma}\Bigl[(1-\gamma)\sum_{k\ge 0}
\gamma^{k}M^{k}e_i\Bigr]
=\frac{1}{2-\alpha_p}\,\bm{\rho}_i$,
where $1-\gamma=\alpha_p(2-\alpha_p)=\alpha_{\mathrm{eff}}$ and
$\bm{\rho}_i$ is exactly the PPR vector on $M$ with restart
$\alpha_{\mathrm{eff}}$. Since $\frac{1}{2-\alpha_p}$ is a positive
constant independent of $j$, the per-source ranking and hence
$\mathcal{T}_i$ are preserved. For (iii), consider $v_i$ and $v_j$
whose shortest-path distance on the original graph exceeds $T$ but
which are connected by a positive-weight even-length path in
$\mathcal{B}$; then $(\hat{A}^{T})_{ij}=0$ while the corresponding
term in (i) is positive.
\end{proof}
\subsection{Shared-Attribute Route Support}

\noindent\textbf{Corollary 2 (Shared-Attribute Route Support).}
For $v_j\neq v_i$, if $v_i$ and $v_j$ share at least one
retained attribute in $\mathcal{B}$, then
\begin{equation}
\pi_i(j)
\geq
\alpha_p(1-\alpha_p)^2
\sum_{m:\,(v_i,a_m),(v_j,a_m)\in E_{\mathcal{B}}}
\frac{W_{im}}{d_i}\frac{W_{jm}}{d_m}
>0,
\label{eq:attribute_route_support}
\end{equation}
regardless of their distance on the original graph.

\begin{proof}
From claim (i) of the expanded Lemma~2 above, all terms in the
even-order expansion are nonnegative. For $v_j\neq v_i$,
retaining the $k=1$ term gives
\[
\pi_i(j)
\geq
\alpha_p(1-\alpha_p)^2 M_{ji}.
\]
Since $M=CR$,
\[
M_{ji}
=
\sum_{m:\,(v_i,a_m),(v_j,a_m)\in E_{\mathcal{B}}}
\frac{W_{im}}{d_i}\frac{W_{jm}}{d_m}.
\]
Substitution yields
Eq.~\eqref{eq:attribute_route_support}. If $v_i$ and $v_j$
share at least one retained attribute, at least one summand
is strictly positive, and hence $\pi_i(j)>0$.
\end{proof}

\noindent\textbf{Discussion.}
Corollary~2 further identifies the source of the reconstructed
affinity. Each shared attribute contributes through the product
of the two node--attribute transition weights, with inverse
scaling by the degree of the corresponding attribute state.
Consequently, frequently occurring attributes are naturally
down-weighted, whereas more distinctive shared attributes exert
a stronger influence on the routing score. The top-$\kappa$ operation retains only the strongest such relations.
The subsequent union symmetrization preserves a selected relation even
when the reverse source does not rank it among its own top-$\kappa$
neighbors, yielding a sparse undirected propagation topology.

\subsection{Statement and Proof of Theorem 1}

\noindent\textbf{Theorem 1 (Gap-Calibrated Decision Robustness).}
For a fixed backbone and cluster-guided objective, let
$r_{(1)}\leq\cdots\leq r_{(m)}$ denote the probe responses collected from
a target-disjoint calibration collection, and define
\[
j^\star
=
\arg\max_{1\leq j<m}\bigl(r_{(j+1)}-r_{(j)}\bigr),
\]
\[
G_{\mathrm{cal}}
=
r_{(j^\star+1)}-r_{(j^\star)},
\qquad
\epsilon_{\mathrm{cal}}
=
\frac{r_{(j^\star)}+r_{(j^\star+1)}}{2}.
\]
If the split induced by the dominant gap agrees with the negative and
positive polarities of the calibration collection, then
$\epsilon_{\mathrm{cal}}$ separates all calibration responses and
maximizes the worst-case margin, whose value is $G_{\mathrm{cal}}/2$.
Moreover, for an unseen response $\Delta Q_t$ with polarity
$y_t\in\{-1,+1\}$, if
$y_t(\Delta Q_t-\epsilon_{\mathrm{cal}})\geq\gamma>0$, then every
perturbed response $\widetilde{\Delta Q}_t=\Delta Q_t+\xi$ with
$|\xi|<\gamma$ preserves the polarity-consistent decision.

\begin{proof}
We prove the two claims separately.

\emph{Separation and margin maximality.}
Let $a=r_{(j^\star)}$ and $b=r_{(j^\star+1)}$, so that
$G_{\mathrm{cal}}=b-a>0$. By the definition of $j^\star$, no calibration
response lies in the open interval $(a,b)$, and hence every response
satisfies either $r\leq a$ or $r\geq b$. Consequently, any threshold
$\epsilon\in(a,b)$ induces the same two-group split of the calibration
collection; under the assumed agreement between this split and the
calibration polarities, such a threshold classifies every calibration
response consistently with its polarity. Among these thresholds, the
worst-case margin to the two boundary responses is
\[
m(\epsilon)
=
\min\{\epsilon-a,\;b-\epsilon\}.
\]
Writing $x=\epsilon-a\in(0,b-a)$ gives
$m=\min\{x,(b-a)-x\}\leq(b-a)/2$, with equality if and only if
$x=(b-a)/2$. The maximizer is therefore unique and given by
\[
\epsilon_{\mathrm{cal}}
=
\frac{a+b}{2},
\qquad
m(\epsilon_{\mathrm{cal}})
=
\frac{b-a}{2}
=
\frac{G_{\mathrm{cal}}}{2},
\]
which proves the first claim.

\emph{Perturbation robustness.}
PoPr decides by the sign of $\Delta Q-\epsilon_{\mathrm{cal}}$, so a
decision is polarity-consistent exactly when this sign equals $y_t$.
Assume $y_t(\Delta Q_t-\epsilon_{\mathrm{cal}})\geq\gamma>0$ and let
$\widetilde{\Delta Q}_t=\Delta Q_t+\xi$ with $|\xi|<\gamma$. Since
$y_t\in\{-1,+1\}$, we have $y_t\xi\geq-|\xi|$, and therefore
\[
y_t(\widetilde{\Delta Q}_t-\epsilon_{\mathrm{cal}})
=
y_t(\Delta Q_t-\epsilon_{\mathrm{cal}})+y_t\xi
\geq
\gamma-|\xi|
>0.
\]
Because this product is strictly positive and $y_t=\pm1$, it follows that
\[
\operatorname{sign}
\bigl(\widetilde{\Delta Q}_t-\epsilon_{\mathrm{cal}}\bigr)
=
y_t,
\]
so the perturbed response yields the same polarity-consistent decision as
the clean one. This completes the proof.
\end{proof}
\noindent\textbf{Interpretation.}
The theorem operates at the level of the decision rule: it identifies
the max-margin threshold induced by an unlabeled response gap and
certifies that the resulting decision is stable under any perturbation
smaller than the response margin. The empirical counterpart, namely
whether the calibrated threshold transfers across datasets, is
established separately and quantitatively in Appendix~G, where the
reconstructed thresholds preserve every gate decision.

\section{Additional Spectral Background}
Since $\hat{L}$ is a real and symmetric matrix, it admits the
eigendecomposition as follows
\begin{equation}
    \hat{L}
    =
    U\Lambda U^{\top},
    \qquad
    \Lambda
    =
    \operatorname{diag}(\lambda_1,\ldots,\lambda_N),
    \label{eq:laplacian_eigendecomposition}
\end{equation}
where $U$ contains orthonormal eigenvectors and
$\lambda_i\in[0,2]$ denotes the corresponding graph frequency; since $\hat{A}$ includes
self-loops, the largest frequency satisfies $\lambda_{\max}<2$. Smaller eigenvalues characterize signals that
vary smoothly over neighboring nodes and primarily encode
community-level information. In contrast, larger eigenvalues
characterize more oscillatory signals that are sensitive to
local cluster boundaries.

For a graph signal matrix $X$, a spectral graph filter can
be expressed as
\begin{equation}
    Y
    =
    U g(\Lambda)U^{\top}X,
    \label{eq:spectral_filter}
\end{equation}
where $g(\cdot)$ denotes its frequency response. A low-pass
filter emphasizes smooth community-level components,
whereas a high-pass filter retains boundary-sensitive
components. Since the spectral response of $\hat{A}$ is
$1-\lambda$, propagation with $\hat{A}$ mainly behaves as
a low-pass operation. Although this property facilitates
neighborhood aggregation, repeated propagation may suppress
high-frequency signals that help distinguish adjacent
clusters \cite{bo2021fagcn}.

{
\section{Additional Related Work}
\subsection{Overview of view-construction designs.}
Table~\ref{tab:axis-comparison} compares representative methods along the
two view-construction axes and the treatment of cluster supervision. Methods that differentiate views spectrally, such as PolyGCL ~\cite{chen2024polygcl}, and methods that differentiate them by reachability, such as
MVGRL ~\cite{hassani2020mvgrl} and CoATA ~\cite{liu2025coata}, form two
disjoint groups, and no existing method occupies both columns; cluster
guidance, where present, is always enabled rather than decided per dataset. The remainder of this appendix elaborates on these
groups and then delineates ARTR from the bipartite-PPR primitive of CoATA.
\label{supp:related}
\begin{table}[t]
\centering
\footnotesize
\setlength{\tabcolsep}{3pt}
\begin{tabular}{lcccc}
\toprule
Method & Spectral & Topology & Guidance & Gating \\
\midrule
GRACE        & \xmk & \xmk & \xmk & \xmk \\
SCGC         & \xmk & \xmk & \xmk & \xmk \\
DCRN         & \xmk & \xmk & \xmk & \xmk \\
HSAN         & \xmk & \xmk & \cmk & \xmk \\
CCGC         & \xmk & \xmk & \cmk & \xmk \\
GraphLearner & \xmk & \xmk & \xmk & \xmk \\
THESAURUS    & \xmk & \xmk & \cmk & \xmk \\
MVGRL        & \xmk & \cmk & \xmk & \xmk \\
PolyGCL      & \cmk & \xmk & \xmk & \xmk \\
CoATA        & \xmk & \cmk & \xmk & \xmk \\
DUET (ours)  & \cmk & \cmk & \cmk & \cmk \\
\bottomrule
\end{tabular}
\caption{A comparison of representative graph contrastive learning and deep
graph clustering methods. \textbf{Spectral}: the paired views pass different
graph-frequency bands. \textbf{Topology}: the paired views differ in node
reachability, i.e., one view exposes relations beyond the propagation horizon
of the input graph. \textbf{Guidance}: the objective contains an explicit
pseudo-label or prototype-driven supervision term. \textbf{Gating}: the method
decides without labels whether that supervision is used at all. CoATA is
developed for semi-supervised node classification and is included as the
closest attribute-routed reconstruction method.}
\label{tab:axis-comparison}
\end{table}

\subsection{Generative and Contrastive Graph Learning}
 
Early deep graph clustering methods mainly follow a reconstruction-based
learning paradigm. VGAE~\cite{kipf2016vgae} learns latent node embeddings
by reconstructing the graph adjacency. DAEGC~\cite{wang2019daegc}
introduces graph attention~\cite{velickovic2018gat} into deep clustering
and refines the learned representations with a self-training objective.
SDCN~\cite{bo2020sdcn} combines a graph autoencoder with a standalone
autoencoder through a delivery operator, and DFCN~\cite{tu2021dfcn}
further performs multi-level fusion between the two branches. These
methods are effective in preserving graph or attribute information, but
their reconstruction objectives are not always directly aligned with
cluster separability.
 
Contrastive learning provides another way to learn clustering-friendly
representations. Inspired by SimCLR~\cite{chen2020simclr} in computer
vision and DGI~\cite{velickovic2019dgi} on graphs, graph contrastive
learning constructs augmented views and aligns their representations.
GRACE~\cite{zhu2020grace} generates two views through random edge dropping
and feature masking, GCA~\cite{zhu2021gca} adapts augmentation strength
according to graph centrality, and GraphCL~\cite{you2020graphcl}
systematically studies graph augmentations for contrastive learning. For
deep graph clustering, SCGC~\cite{liu2023scgc} decouples propagation from
the encoder and introduces neighborhood-oriented contrast. HSAN~\cite{liu2023hsan}
strengthens the contrastive signal by mining hard samples, DCRN~\cite{liu2022dcrn}
reduces dual correlations to alleviate representation collapse, and
S$^3$GC~\cite{devvrit2022s3gc} improves scalability through neighborhood
sampling. These studies establish contrastive learning as an effective
framework for deep graph clustering. Our work builds on this line but
focuses on the construction of complementary views: instead of relying on
view perturbations along a single axis, DUET differentiates views along
spectral and topological axes.
 
\subsection{Spectral Graph Learning}
 
Spectral perspectives provide useful tools for understanding graph neural
networks and graph contrastive learning. The propagation operation in
GCN~\cite{kipf2017gcn} can be interpreted as a smoothing process, which
helps explain its effectiveness on homophilous graphs. However, excessive
smoothing may weaken boundary-sensitive signals that are useful for
separating adjacent clusters. FAGCN~\cite{bo2021fagcn} explicitly studies
the importance of high-frequency information and argues that useful graph
representations should not be restricted to low-frequency components.
PolyGCL~\cite{chen2024polygcl} further introduces polynomial spectral
filters into graph contrastive learning, showing that spectral filtering
can improve view construction.
 
These spectral studies are closely related to the motivation of CBSC.
The difference is that DUET does not only introduce a spectral
transformation within one view. It pairs the community--boundary
spectral composition with a topological-axis view constructed by ARTR,
so that boundary-sensitive graph signals and long-range
attribute-consistent relations can be considered together. This design reduces view homogenization in
contrastive graph clustering.
 
\subsection{Adaptive Training and Rethinking Studies}
 
Balancing multiple objectives has been widely studied in deep learning.
GradNorm~\cite{chen2018gradnorm} balances multi-task learning by
normalizing gradients across tasks. DWA~\cite{liu2019dwa} adjusts task
weights according to the relative rate of loss decrease. Kendall
et~al.~\shortcite{kendall2018uncertainty} learn task weights through uncertainty
estimation. Curriculum learning~\cite{bengio2009curriculum} and
self-paced learning~\cite{kumar2010selfpaced} adjust the order or
importance of samples during training. These methods adapt the magnitude,
schedule, or sample weights of training objectives, but they typically
assume that the objective being optimized is beneficial.
 
A related line of work re-examines components that are commonly used in
contrastive learning or deep clustering. ProGCL~\cite{xia2022progcl}
shows that naively using hard negatives can be counterproductive in graph
contrastive learning. Shaheen et al.~\shortcite{shaheen2025rdc} revisit the role of
fine-tuning in deep clustering and show that self-supervised
representations can already be competitive in some settings. We follow this
line of rethinking, but ask a different question: whether the
cluster-guided objective should be activated at all. PoPr therefore
differs from adaptive loss weighting, which tunes the strength of a loss
that is assumed to be useful. Within the DUET training framework, PoPr
probes the unsupervised response of the cluster-guided loss and then
keeps or rolls it back.
 
\subsection{Relation to Bipartite-PPR Graph Augmentation}
\label{supp:coata}
 
Attribute-driven topology reconstruction provides a way to recover node
relations that are not visible in the observed edge set.
CoATA~\cite{liu2025coata} is the closest representative of this line: it
propagates node attributes over the observed graph, projects the
propagated features onto a weighted node--attribute bipartite graph, and
applies push-based PPR to extract sparse long-range node relations. The
bipartite-PPR reconstruction primitive is due to Liu
et~al.~\cite{liu2025coata}, and DUET shares with CoATA the view that the
observed topology alone is insufficient and that attribute-mediated
routing can expose relations beyond a fixed propagation radius. The two
methods, however, place this primitive in different learning paradigms:
CoATA uses the reconstructed graph as a label-supervised augmentation
channel for node classification, whereas DUET uses it as one of two
functionally differentiated views under a fully unsupervised clustering
objective. Four differences follow from this.
 
(1) \emph{Different problem settings.} CoATA is developed for
semi-supervised node classification, where the augmented graph is
optimized through label-dependent prediction and alignment objectives,
and its quality is ultimately measured by classification accuracy on
labeled nodes. In contrast, DUET addresses fully unsupervised deep graph
clustering, where ground-truth labels are unavailable at every stage.
The reconstructed topology in DUET is therefore not evaluated by its
contribution to labeled prediction, but by whether the view it induces
remains complementary to the spectral-axis view and yields a compact and
separable cluster structure.
 
(2) \emph{Different roles of the reconstructed topology.} In CoATA, the
reconstructed graph acts as an augmented replica of the original graph
and is paired with it inside a shared-GNN dual-channel model; the two
channels differ in their input topology but stay on the same
construction axis. In DUET, ARTR is deliberately paired with CBSC rather
than with the original graph. CBSC retains the original topology and
varies the spectral response by composing a residual low-pass branch
with a high-pass branch, whereas ARTR retains the original attribute
signal and varies the topology. The two views are thus differentiated
along orthogonal axes instead of being two perturbations of a single
construction axis.
 
(3) \emph{Different construction of the routed topology.} ARTR differs
from the bipartite-PPR primitive in three respects. First, routing and
propagation are decoupled: the routing attributes $\bar{X}$ are used only
to build the bipartite graph and to select neighbors, while the
propagation carried out on the reconstructed topology returns to the
original attributes $X$, so the resulting view does not inherit the
smoothing already applied during routing. Second, the directed
top-$\kappa$ selections are converted into an undirected binary support
by union symmetrization, so a strong one-directional relation is
preserved instead of being discarded, and the retained relation carries
no residual PPR magnitude into the propagation stage. Third, Lemma~2
characterizes what this construction computes: the node-side PPR on the
bipartite graph is exactly PPR on an attribute-induced graph $M$ with
effective restart probability $\alpha_{\mathrm{eff}}=\alpha_p(2-\alpha_p)$,
which is never explicitly materialized, and the resulting relations are
hop-unbounded with respect to the original graph.
 
(4) \emph{Different optimization paths.} CoATA optimizes a shared GNN
across its two channels using label-dependent prediction and
cross-channel alignment objectives. DUET uses parameter-unshared MLP
encoders so that the difference between the two views is not absorbed by
a shared backbone, anchors both views to the original topology, and
places the pseudo-cluster supervision under PoPr control, which probes
the unsupervised response of the cluster-guided loss and then keeps or
rolls it back. Consequently, the reconstructed topology receives no label
signal at any point of training.
 
In summary, CoATA performs label-supervised attribute-augmented graph
construction for node classification, whereas ARTR is a
routing-decoupled and union-symmetrized topological-axis view whose
value arises from being paired with a spectral-axis view under
polarity-aware unsupervised optimization. The advance of DUET lies in
the functional spectral--topological differentiation of the two
clustering views and in the polarity-aware control of the
cluster-guided objective.
}
 
{
\section{Methodological Details}
\label{supp:method}
\subsection{Propagation--Encoding Decoupling}
 
Following recent simplification trends in graph self-supervised
learning~\cite{liu2023scgc}, DUET separates graph-dependent
transformation from representation encoding. CBSC and ARTR perform all
graph-dependent operations before model training, whereas the encoders
contain only MLP layers. Consequently, the two encoders share the same
architecture, and the differences between the two views arise from
their propagated inputs rather than from architectural asymmetry. The
spectral-axis view uses the original topology and combines low- and
high-frequency signals, while the topological-axis view performs
residual low-pass propagation on an attribute-routed topology. Since
the graph-dependent transformations are executed only once, the
encoder avoids per-epoch graph propagation. The remaining per-epoch
computation consists primarily of the two MLP forward passes and the
contrastive objectives.
\subsection{Detailed ARTR Preprocessing}
 
For routing preprocessing, the nonnegative symmetric adjacency
$A_{\mathrm r}$ is obtained by additively coalescing the input
edge list and its reversal. After adding unit self-loops, it is
normalized as
\begin{equation}
\hat{A}_{\mathrm r}
=
D_{\mathrm r}^{-\frac12}
(A_{\mathrm r}+I)
D_{\mathrm r}^{-\frac12},
\label{eq:supp_routing_normalization}
\end{equation}
where $D_{\mathrm r}=\operatorname{diag}\!\left((A_{\mathrm r}+I)
\mathbf{1}\right)$ is the degree matrix of the self-looped routing
adjacency, matching Definition~3 of the main paper.
 
Given routing propagation order $T_{\mathrm r}$ and residual
coefficient $\alpha_{\mathrm r}$, the routing attributes are
\begin{equation}
\bar{X}
=
\operatorname{Prop}_{T_{\mathrm r},\alpha_{\mathrm r}}
\!\left(X;\hat{A}_{\mathrm r}\right).
\label{eq:supp_routing_attributes}
\end{equation}
 
After thresholding, the weighted degrees are
$d_i=\sum_m W_{im}$ and $d_m=\sum_i W_{im}$. States with
positive weighted degree form $V_+$ and $\mathcal{A}_+$;
zero-degree states do not participate in the diffusion.
 
For each active source $v_i$, we retain its non-self top-$\kappa$
node-side PPR selections $\mathcal{T}_i$. The directed selections are
converted into an undirected binary support by union symmetrization:
an edge $(i,j)$ is retained if $j\in\mathcal{T}_i$ or
$i\in\mathcal{T}_j$. Therefore, a high-PPR relation selected from only
one direction is preserved rather than removed. This construction is
equivalent to the max operation in Eq.~(6) of the main paper.
 
The reconstructed adjacency is normalized with self-loops as
\begin{equation}
\hat{A}_{\mathrm{ARTR}}
=
\tilde{D}_{\mathrm{ARTR}}^{-\frac12}
(A_{\mathrm{ARTR}}+I)
\tilde{D}_{\mathrm{ARTR}}^{-\frac12},
\label{eq:supp_artr_normalization}
\end{equation}
where
\[
(\tilde{D}_{\mathrm{ARTR}})_{ii}
=
1+\sum_{j=1}^{N}(A_{\mathrm{ARTR}})_{ij}.
\]
 
\subsection{ARTR Precomputation Profile}
 
We profile the one-time ARTR construction using $20$ CPU workers.
The profiled sparse implementation preserves the edge sets of the
corresponding dense construction under the same environment on all five
datasets. Wall-clock time excludes data loading but includes feature
masking, routing propagation, bipartite construction, node-wise
forward-push diffusion, top-$\kappa$ selection, union symmetrization,
and serialization. Peak memory is measured as the aggregate proportional
set size (PSS) of the parent process and its workers, thereby avoiding
double-counting shared pages.
 
\begin{table}[t]
\centering
\small
\setlength{\tabcolsep}{3.5pt}
\begin{tabular}{lrrrr}
\toprule
Dataset
& $B$ (M)
& Time
& PSS
& Graph \\
&
& (min)
& (GiB)
& (MiB) \\
\midrule
Cora     & 0.516 & 2.67   & 1.75  & 0.30 \\
CiteSeer & 0.658 & 3.95   & 1.98  & 0.27 \\
ACM      & 1.377 & 7.26   & 3.45  & 0.77 \\
DBLP     & 0.266 & 2.10   & 1.21  & 0.25 \\
AMAP     & 5.489 & 107.87 & 11.44 & 9.32 \\
\bottomrule
\end{tabular}
\caption{Single-run ARTR preprocessing profile with $20$ CPU workers.
$B=\operatorname{nnz}(W)$ is the number of retained node--attribute
incidences, PSS denotes peak aggregate proportional set size, and Graph
is the serialized sparse adjacency size.}
\label{tab:artr_precompute}
\end{table}
 
As reported in Table~\ref{tab:artr_precompute}, node-wise forward-push
diffusion dominates the one-time preprocessing cost, particularly on
AMAP, whereas the top-$\kappa$ output remains compact across all
datasets. The resulting topology is subsequently
reused throughout training and incurs no repeated graph propagation. We note that the node-wise forward-push diffusion is embarrassingly
parallel across source nodes, so the wall-clock time on AMAP scales
inversely with the number of CPU workers. Moreover, the truncation
threshold $\epsilon_p$ and the routing threshold $\theta$ offer a
direct accuracy--cost trade-off for larger graphs, since relaxing
either shrinks the bipartite support before diffusion. Because the
reconstruction is a one-time cost and the per-epoch training cost is
independent of $|E|$, the preprocessing does not enter the training
loop on any dataset.
 
\subsection{Complete PoPr Training Schedule}
\label{supp:popr_schedule}
 
Algorithm~\ref{alg:popr} summarizes the complete warm-up, probing,
decision, rollback, and continuation schedule of PoPr.
\begin{algorithm}[t]
\small
\caption{Complete Training Schedule of Polarity Probing (PoPr)}
\label{alg:popr}
\begin{algorithmic}[1]
\Require Graph $G$; model $M_{\theta}$; warm-up length
$T_{\mathrm{warm}}$; trial length $T_{\mathrm{trial}}$; probe weight
$\lambda^{\ast}$; threshold $\epsilon$; maximum epoch budget
$T_{\max}$.
\Ensure Trained model $M_{\theta}$.
\State Initialize the global epoch counter $e\gets0$
\State Train with $\lambda_{\mathrm{clus}}=0$ until
$e=T_{\mathrm{warm}}$, increasing $e$ after each epoch
\State Generate pseudo-labels and compute $Q_0\gets Q(Z)$
\State Checkpoint the model, optimizer, and pseudo-label states as
$\mathcal{H}_0$
\State Train with $\lambda_{\mathrm{clus}}=\lambda^{\ast}$ for
$T_{\mathrm{trial}}$ epochs while increasing $e$
\State Compute $Q_1\gets Q(Z)$
\If{$Q_1-Q_0>\epsilon$}
    \State Set $\lambda_{\mathrm{clus}}\gets\lambda^{\ast}$
    \Comment{\textsc{Keep}}
\Else
    \State Restore the training state from $\mathcal{H}_0$
    \State Keep the current value of $e$
    \State Set $\lambda_{\mathrm{clus}}\gets0$
    \Comment{\textsc{Rollback}}
\EndIf
\State Continue training until $e=T_{\max}$ or early stopping is
triggered
\State \Return $M_{\theta}$
\end{algorithmic}
\end{algorithm}
The schedule proceeds in five stages. During warm-up, the cluster-guided
loss is disabled ($\lambda_{\mathrm{clus}}=0$) so that the two views are
first aligned by the view-level objectives alone; probing a randomly
initialized representation would otherwise measure initialization noise
rather than the effect of the loss. At the end of warm-up, pseudo-labels
are generated once, the reference response $Q_0$ is recorded, and the
model, optimizer, and pseudo-label states are checkpointed as
$\mathcal{H}_0$. The probing stage then activates the cluster-guided loss
at its full weight $\lambda^{\ast}$ for $T_{\mathrm{trial}}$ epochs and
records $Q_1$; using the full weight rather than a reduced one keeps the
probe consistent with the branch that would actually be retained.
The decision stage compares the response $Q_1 - Q_0$ against the
threshold $\epsilon$. A response exceeding $\epsilon$ retains the
trial branch, and training continues with $\lambda_{\mathrm{clus}} =
\lambda^{*}$. A response not exceeding $\epsilon$ restores the
training state from $\mathcal{H}_0$ and permanently disables the
loss, even when the response itself is positive, since a positive
but sub-threshold tightening more likely reflects the consolidation
of pseudo-label noise than a genuine boundary improvement. Note that the global epoch counter $e$
is not restored on rollback, so the discarded trial epochs are still
charged against the training budget and a rolled-back run never obtains
extra optimization steps. This convention also explains why a
rolled-back DUET run is not numerically identical to the corresponding
\textsc{Always-Off} run in Table~\ref{tab:popr_fixed_gate}: the two
runs share the same optimization state immediately after the
restoration of $\mathcal{H}_0$, but the discarded trial epochs shift
the subsequent evaluation grid and the early-stopping window, which
accounts for the residual differences of at most $0.04$ points in ACC
on Cora and AMAP. Because the decision is made once and yields a
binary outcome, the entire procedure adds only two silhouette evaluations
and one parameter checkpoint to training, which is consistent with the
measured overhead reported in Table~\ref{tab:overhead}.}

\section{Detailed Experimental Setup}

{
\stitle{Datasets.}
We evaluate DUET on five widely used attributed graph clustering
datasets, whose statistics are reported in the main paper.
These datasets come from three domains: (1) citation networks (Cora and
CiteSeer), (2) paper/author networks (ACM and DBLP), and (3) a
co-purchase network (AMAP). In the citation networks, each node denotes
a publication and each edge denotes a citation link between two
publications; the attribute of a node is the bag-of-words representation
of its content, and nodes are labeled by research topic. ACM is a paper
network in which two papers are connected when they share at least one
common author, and the node attributes are given by the bag-of-words of
paper keywords. DBLP is an author network in which two authors are
connected when they have co-authored at least one paper, and the node
attributes are likewise given by the bag-of-words of their keywords.
AMAP is a segment of the Amazon co-purchase graph, where each node is a
product, edges connect products that are frequently purchased together,
and the node attributes are the bag-of-words of product reviews. For all
datasets, the graph is treated as undirected and unweighted, and the
number of clusters $C$ is set to the number of ground-truth classes.
Ground-truth labels are used only for evaluation.

\stitle{Baselines.}
We compare DUET with eight competitive deep graph clustering methods,
which can be categorized into three groups. (1) \emph{Generative
methods}, i.e., DAEGC~\cite{wang2019daegc}, SDCN~\cite{bo2020sdcn}, and
DFCN~\cite{tu2021dfcn}. DAEGC introduces graph attention into deep
clustering and refines the learned representations with a self-training
objective. SDCN couples a graph autoencoder with a standalone
autoencoder through a delivery operator, and DFCN further performs
multi-level fusion between the two branches. (2) \emph{Contrastive
methods}, i.e., DCRN~\cite{liu2022dcrn} and CCGC~\cite{yang2023ccgc}.
DCRN reduces sample-level and feature-level correlations to alleviate
representation collapse, whereas CCGC exploits high-confidence
clustering information to construct more reliable positive and negative
pairs. (3) \emph{Recent strong baselines}, i.e.,
S$^3$GC~\cite{devvrit2022s3gc}, GraphLearner~\cite{yang2024graphlearner},
and THESAURUS~\cite{deng2025thesaurus}.
S$^3$GC improves scalability through neighborhood sampling with a
contrastive objective, GraphLearner replaces handcrafted augmentations
with fully learnable ones, and THESAURUS performs contrastive graph
clustering by swapping fused Gromov--Wasserstein couplings.
For all baselines, the reported results are taken from published
comparisons on the same benchmarks whenever available; otherwise, we run
the public implementations with the dataset-specific settings
recommended in the original papers. For baselines that do not provide
dataset-specific defaults, we tune their key hyperparameters within the
ranges suggested by the original papers and report the best achieved
results. Reproduced results are averaged over five random seeds and reported as mean $\pm$ standard deviation, whereas quoted results follow their original sources.

\stitle{Metrics.}
To comprehensively evaluate the quality of the identified clusters, we
employ four widely established metrics~\cite{liu2022survey}.
(1) Accuracy (ACC) computes the proportion of correctly clustered nodes
after the optimal one-to-one correspondence between predicted clusters
and ground-truth classes is determined by the Kuhn--Munkres algorithm.
(2) Normalized Mutual Information (NMI) quantifies the information
shared between the predicted partition and the ground truth, normalized
by the entropy of the two distributions so that the values remain
comparable across different cluster numbers. (3) Adjusted Rand Index
(ARI) measures the agreement between the two partitions by counting the
node pairs that are assigned to the same or to different clusters, while
adjusting for the probability of chance agreement. (4) Macro F1-score
(F1) is the harmonic mean of precision and recall averaged over
clusters under the same optimal correspondence, and therefore remains
informative when the cluster sizes are imbalanced. For all four metrics,
a larger value indicates better clustering performance. In addition, we
report Avg.Rank over the 20 dataset--metric pairs to summarize the
overall performance, where a smaller value is better.

\stitle{Code and data.}
Our code and data are publicly available at
\url{https://github.com/swu-graph-lab/DUET}. The repository
provides the complete implementation, namely the ARTR preprocessing
pipeline (routing propagation, bipartite construction, truncated
forward push, top-$\kappa$ selection, and union symmetrization), the
CBSC view construction, the three training objectives, and the training
loop with the PoPr probe--checkpoint--rollback logic. All five
benchmark datasets and the reconstructed ARTR topologies are included,
so every reported number can be reproduced directly. The accompanying
documentation lists the exact per-dataset commands, which coincide with
the settings of Table~\ref{tab:hyperparams}, together with the switches
that reproduce each ablation variant.

\stitle{Parameters.}
All algorithms are conducted on a Linux server equipped with an Intel
Xeon(R) Silver 4210 CPU (@2.20GHz), 1\,TB of RAM, and an NVIDIA RTX
A4000 GPU with 16\,GB memory. Before view construction, node attributes
are $\ell_2$-normalized and globally zero attribute dimensions are additionally removed during the ARTR routing preprocessing. Each view-specific encoder is a one-layer MLP consisting of a
linear map, an ELU activation, and an $\ell_2$ normalization, and the two encoders do not share parameters, so that the
difference between the two views is not absorbed by a shared
backbone. Since each encoder contains only a single linear layer,
no dropout is applied. DUET is optimized with Adam. Following the
evaluation protocol adopted by prior deep graph clustering
work~\cite{liu2023scgc,yang2023ccgc}, clustering metrics are computed
every five epochs by applying $K$-means~\cite{macqueen1967kmeans} to the
fused representation $Z=(Z^{(1)}+Z^{(2)})/2$, and the best result over
training is reported under an early-stopping patience window. All baselines that we reproduce are evaluated under exactly the same protocol, and the quoted results follow the same best-over-training convention adopted in their original papers, so the comparison reported in the main paper is protocol-consistent.

Several settings are shared across all datasets rather than tuned per
dataset. The PoPr trial length is $T_{\mathrm{trial}}=30$, the trial
weight is $\lambda^{\ast}=1.0$, and the reference decision threshold is
$\epsilon=0.17$. The PPR restart probability $\alpha_p$ and the
forward-push truncation threshold $\epsilon_p$ of ARTR are likewise
shared. During training, an isotropic Gaussian perturbation with
standard deviation $0.01$ is applied to both view inputs as a standard
input-level regularizer, using the same magnitude for the two views so that it acts as a
regularizer rather than a view-differentiation mechanism, and
gradients are clipped
to a maximum $\ell_2$ norm of $1.0$; both values are fixed across all
datasets. For the silhouette probe~\cite{rousseeuw1987silhouette}, all
nodes are used when $N\leq 5000$; otherwise a fixed sample of $2000$
nodes is drawn once and reused for both probe evaluations, so that $Q_0$
and $Q_1$ are computed on the same node set and their difference is not
affected by sampling variance. This sampling rule applies only to AMAP
among the five benchmarks. Table~\ref{tab:hyperparams} lists the
complete shared and per-dataset hyperparameter settings; values not
overridden per dataset follow the shared defaults.
\begin{table}[!htbp]
\centering
\footnotesize
\setlength{\tabcolsep}{1pt}
\renewcommand{\arraystretch}{1.6}
\begin{tabular}{@{}lccccc@{}}
\toprule
Hyperparameter & Cora & CiteSeer & ACM & DBLP & AMAP \\
\midrule
\multicolumn{6}{l}{\textit{Optimization}} \\
Learning rate                    & 5e-4 & 5e-4 & 1e-3 & 1e-3 & 5e-4 \\
Weight decay                     & 5e-4 & 5e-4 & 1e-3 & 5e-4 & 5e-4 \\
Maximum epochs               & 1000 & 1000 & 1000 & 1000 & 1000 \\
Early-stopping patience          & 350  & 350  & 350  & 350  & 350  \\
Evaluation interval              & 5    & 5    & 5    & 5    & 5    \\
\midrule
\multicolumn{6}{l}{\textit{Encoder}} \\
Hidden / embedding dim.          & 500  & 500  & 256  & 256  & 256  \\
\midrule
\multicolumn{6}{l}{\textit{View construction}} \\
Final-view propagation order $T$       & 2    & 2    & 2    & 2    & 2    \\
Final-view residual coefficient $\alpha$
                                       & 0.5  & 0.3  & 0.5  & 0.5  & 0.5  \\
CBSC community order $T_{\ell}$        & 3    & 3    & 2    & 2    & 2    \\
CBSC boundary order $T_h$              & 1    & 1    & 1    & 1    & 1    \\
CBSC composition coefficient $\beta$   & 0.9  & 0.5  & 0.7  & 0.7  & 0.7  \\
ARTR routing order $T_{\mathrm{r}}$     & 2    & 2    & 2    & 2    & 2    \\
ARTR routing coefficient $\alpha_{\mathrm{r}}$
                                       & 0.5  & 0.5  & 0.5  & 0.5  & 0.5  \\
ARTR routing threshold $\theta$         & 5e-4 & 5e-4 & 5e-4 & 5e-4 & 5e-4 \\
ARTR neighbor count $\kappa$            & 4    & 3    & 9    & 2    & 31   \\
\midrule
\multicolumn{6}{l}{\textit{Loss terms}} \\
Structural weight $\lambda_{\mathrm{struct}}$ & 1.0 & 1.0 & 0.5 & 0.5 & 0.5 \\
Temperature $\tau_c$             & 0.5  & 1.0  & 0.5  & 0.5  & 0.5  \\
Temperature $\tau_s$             & 1.0  & 1.0  & 1.0  & 1.0  & 1.0  \\
Temperature $\tau_g$             & 0.5  & 0.5  & 0.5  & 0.5  & 0.5  \\
Confidence ratio $p$             & 0.7  & 0.7  & 0.9  & 0.9  & 0.7  \\
\midrule
\multicolumn{6}{l}{\textit{Pseudo-labels and PoPr}} \\
Pseudo-label update interval     & 10   & 10   & 10   & 10   & 10   \\
$K$-means \texttt{n\_init}       & 20   & 20   & 20   & 20   & 20   \\
Warm-up length $T_{\mathrm{warm}}$ & 50 & 50   & 50   & 150  & 50   \\
Trial length $T_{\mathrm{trial}}$  & 30 & 30   & 30   & 30   & 30   \\
Probe weight $\lambda^{\ast}$    & 1.0  & 1.0  & 1.0  & 1.0  & 1.0  \\
Threshold $\epsilon$             & 0.17 & 0.17 & 0.17 & 0.17 & 0.17 \\
\bottomrule
\end{tabular}
\caption{Per-dataset hyperparameter settings of DUET. All
models are optimized with Adam. The PPR restart probability
$\alpha_p = 0.5$ and the forward-push truncation threshold
$\epsilon_p = 10^{-5}$ of ARTR are shared across all datasets and
are not tuned per dataset, as are the input perturbation scale
($0.01$) and the gradient-clipping norm ($1.0$). DBLP uses a longer
warm-up
($T_{\mathrm{warm}} = 150$) because its sparse topology (average
degree $\approx 1.7$) slows the stabilization of pseudo-labels,
and probing an unstable partition would measure pseudo-label drift
rather than the effect of the cluster-guided loss.}
\label{tab:hyperparams}
\end{table}

\stitle{Label usage.}
DUET is trained without any ground-truth label. No label enters a loss
term, the pseudo-label generation, the silhouette probe, or the PoPr
gate: the gate is driven solely by the unsupervised response $\Delta Q$,
and the leave-one-dataset-out thresholds in
Table~\ref{tab:lodo_threshold} are reconstructed from unlabeled
responses alone. PoPr therefore differs from a per-dataset
choice of $\lambda_{\mathrm{clus}}$, which would place a label-dependent
decision inside the method and could not be reproduced at deployment
time. The evaluation convention described above is applied identically
to DUET and to every reproduced baseline, and it is independent of the
gate: the controlled cross-backbone experiment in
Table~\ref{tab:ccgc_popr} instead reports \emph{final-checkpoint} scores
under a matched budget of accepted optimizer updates, and PoPr attains
the highest mean ACC and F1 there as well.
}

\section{Additional Experiments}

\subsection{Additional Ablation Analysis}

The main paper reports the component ablation under ACC.
Table~\ref{tab:ablation_full} provides the complete results under all
four metrics. Each component is required for \emph{consistent}
performance across graph types, as the following observations show.
\begin{table*}[t]
\centering
\footnotesize
\setlength{\tabcolsep}{5pt}
\renewcommand{\arraystretch}{1.05}
\begin{tabular}{@{}llccccc@{}}
\toprule
Data & Met. & Full \textit{DUET} & w/o CBSC & w/o ARTR & w/o $\mathcal{L}_{\mathrm{struct}}$ & w/o $\mathcal{L}_{\mathrm{clus}}$ \\
\midrule
\multirow{4}{*}{Cora} & ACC & 75.95{\scriptsize$\pm$0.14} & \textbf{76.37}{\scriptsize$\pm$0.22} & 76.19{\scriptsize$\pm$1.97} & 71.42{\scriptsize$\pm$0.17} & 75.97{\scriptsize$\pm$0.15} \\
 & NMI & 59.49{\scriptsize$\pm$0.14} & 60.14{\scriptsize$\pm$0.19} & \textbf{60.53}{\scriptsize$\pm$1.17} & 52.92{\scriptsize$\pm$0.62} & 59.46{\scriptsize$\pm$0.19} \\
 & ARI & 56.43{\scriptsize$\pm$0.26} & 56.95{\scriptsize$\pm$0.45} & \textbf{56.97}{\scriptsize$\pm$2.77} & 48.54{\scriptsize$\pm$0.32} & 56.42{\scriptsize$\pm$0.29} \\
 & F1 & 74.13{\scriptsize$\pm$0.43} & \textbf{74.63}{\scriptsize$\pm$0.12} & 74.63{\scriptsize$\pm$1.39} & 69.84{\scriptsize$\pm$0.20} & 74.12{\scriptsize$\pm$0.16} \\
\midrule
\multirow{4}{*}{CiteSeer} & ACC & \textbf{70.60}{\scriptsize$\pm$0.03} & 70.13{\scriptsize$\pm$0.24} & 70.16{\scriptsize$\pm$0.09} & 70.18{\scriptsize$\pm$0.08} & 70.10{\scriptsize$\pm$0.12} \\
 & NMI & 44.79{\scriptsize$\pm$0.14} & \textbf{45.39}{\scriptsize$\pm$0.30} & 45.25{\scriptsize$\pm$0.25} & 45.04{\scriptsize$\pm$0.02} & 44.83{\scriptsize$\pm$0.16} \\
 & ARI & \textbf{47.54}{\scriptsize$\pm$0.10} & 46.96{\scriptsize$\pm$0.38} & 46.86{\scriptsize$\pm$0.23} & 46.80{\scriptsize$\pm$0.05} & 46.47{\scriptsize$\pm$0.21} \\
 & F1 & \textbf{66.65}{\scriptsize$\pm$0.07} & 66.07{\scriptsize$\pm$0.25} & 66.21{\scriptsize$\pm$0.16} & 66.21{\scriptsize$\pm$0.12} & 65.86{\scriptsize$\pm$0.13} \\
\midrule
\multirow{4}{*}{ACM} & ACC & \textbf{93.94}{\scriptsize$\pm$0.03} & 93.57{\scriptsize$\pm$0.08} & 93.09{\scriptsize$\pm$0.14} & 93.80{\scriptsize$\pm$0.09} & 92.92{\scriptsize$\pm$0.05} \\
 & NMI & \textbf{77.52}{\scriptsize$\pm$0.09} & 76.53{\scriptsize$\pm$0.24} & 74.89{\scriptsize$\pm$0.46} & 77.23{\scriptsize$\pm$0.32} & 74.50{\scriptsize$\pm$0.12} \\
 & ARI & \textbf{82.82}{\scriptsize$\pm$0.07} & 81.86{\scriptsize$\pm$0.21} & 80.56{\scriptsize$\pm$0.37} & 82.46{\scriptsize$\pm$0.26} & 80.12{\scriptsize$\pm$0.13} \\
 & F1 & \textbf{93.95}{\scriptsize$\pm$0.03} & 93.58{\scriptsize$\pm$0.08} & 93.10{\scriptsize$\pm$0.14} & 93.81{\scriptsize$\pm$0.10} & 92.92{\scriptsize$\pm$0.05} \\
\midrule
\multirow{4}{*}{DBLP} & ACC & 82.23{\scriptsize$\pm$0.03} & \textbf{82.53}{\scriptsize$\pm$0.07} & 82.27{\scriptsize$\pm$0.13} & 82.37{\scriptsize$\pm$0.08} & 80.68{\scriptsize$\pm$0.24} \\
 & NMI & 53.09{\scriptsize$\pm$0.08} & \textbf{53.48}{\scriptsize$\pm$0.15} & 53.31{\scriptsize$\pm$0.19} & 53.35{\scriptsize$\pm$0.13} & 50.56{\scriptsize$\pm$0.37} \\
 & ARI & 58.95{\scriptsize$\pm$0.07} & \textbf{59.65}{\scriptsize$\pm$0.18} & 59.03{\scriptsize$\pm$0.27} & 59.28{\scriptsize$\pm$0.15} & 55.67{\scriptsize$\pm$0.52} \\
 & F1 & 81.86{\scriptsize$\pm$0.04} & \textbf{82.08}{\scriptsize$\pm$0.08} & 81.93{\scriptsize$\pm$0.12} & 81.98{\scriptsize$\pm$0.07} & 80.39{\scriptsize$\pm$0.23} \\
\midrule
\multirow{4}{*}{AMAP} & ACC & \textbf{80.44}{\scriptsize$\pm$0.05} & 76.96{\scriptsize$\pm$0.09} & 78.16{\scriptsize$\pm$0.05} & 75.25{\scriptsize$\pm$0.03} & 80.40{\scriptsize$\pm$0.08} \\
 & NMI & 69.40{\scriptsize$\pm$0.07} & 68.57{\scriptsize$\pm$0.18} & \textbf{70.03}{\scriptsize$\pm$0.03} & 64.83{\scriptsize$\pm$0.10} & 69.30{\scriptsize$\pm$0.08} \\
 & ARI & 60.93{\scriptsize$\pm$0.06} & 60.10{\scriptsize$\pm$0.21} & \textbf{61.51}{\scriptsize$\pm$0.08} & 57.18{\scriptsize$\pm$0.07} & 60.83{\scriptsize$\pm$0.16} \\
 & F1 & \textbf{79.24}{\scriptsize$\pm$0.06} & 71.56{\scriptsize$\pm$0.15} & 72.14{\scriptsize$\pm$0.01} & 69.99{\scriptsize$\pm$0.03} & 79.22{\scriptsize$\pm$0.07} \\
\midrule
\multirow{4}{*}{Avg.} & ACC & \textbf{80.63} & 79.91 & 79.97 & 78.60 & 80.01 \\
 & NMI & \textbf{60.86} & 60.82 & 60.80 & 58.67 & 59.73 \\
 & ARI & \textbf{61.33} & 61.10 & 60.99 & 58.85 & 59.90 \\
 & F1 & \textbf{79.17} & 77.58 & 77.60 & 76.37 & 78.50 \\
\bottomrule
\end{tabular}
\caption{Component ablation under all four metrics (\%, mean$\pm$std over
five seeds). Each column removes one component from the full
\textit{DUET} model. The best value in each row is in bold, and Avg.
denotes the mean over the five datasets.}
\label{tab:ablation_full}
\end{table*}
(1) Removing any single component degrades the averaged performance on
all four metrics. Structural anchoring is the most costly to remove:
discarding $\mathcal{L}_{\mathrm{struct}}$ lowers the averaged ACC and
F1 by $2.03$ and $2.80$ points, reaching $4.53$ and $5.19$ points in ACC
on Cora and AMAP. A single-axis ablation leaves this anchoring intact,
so the two families of ablation are measured at different levels.

(2) The two directions of error are strongly asymmetric. Discarding an
axis costs
up to $7.68$ points, reached on the dense AMAP graph, where dropping
CBSC or ARTR costs $7.68$ and $7.10$ points in F1. In the opposite direction, the best single-axis variant exceeds the full model by at most
$1.04$ points across the $20$ dataset--metric pairs; this maximum is attained only on Cora
NMI, and apart from this single case every positive margin stays within $0.70$ points. Retaining
both axes caps the worst case at $1.04$ points while avoiding a
$7.68$-point loss. This trade-off matters because the axis to discard
cannot be identified without labels.

(3) Part of the single-axis advantage is not separable from seed
variation. On
Cora, the w/o ARTR variant exhibits standard deviations of
$1.17$--$2.77$ across the four metrics, one order of magnitude larger
than those of the full model ($0.14$--$0.43$), so its nominal margins of
$0.24$--$1.04$ points are not separated from run-to-run noise. The DBLP
margins are smaller but more stable, which matches its average degree
of approximately $1.7$: under such sparsity, the
reconstructed topology contributes limited additional reachability, and
the conservative composition setting further restricts the influence of
the high-pass branch.

(4) Cluster guidance helps only under positive polarity. Removing
$\mathcal{L}_{\mathrm{clus}}$ reduces ACC, ARI, and F1 on CiteSeer, and
all four metrics on ACM and DBLP; the only exception is CiteSeer NMI,
which changes by $+0.04$ and is therefore within seed-level noise. The
largest drop is $3.28$ points in ARI on DBLP, whereas removal has
almost no effect on Cora and AMAP, where the differences stay within
$0.10$ points because PoPr rolls the loss back on these two datasets.
This agrees with the fixed-gating results in
Table~\ref{tab:popr_fixed_gate} and provides a further instance of the
dataset-dependent polarity that motivates PoPr.

\subsection{Reliability and Transferability Analysis of PoPr}

The main paper summarizes the reliability and transferability of PoPr
through a three-panel figure. Here, we provide the corresponding
fixed-gating results, seed-level evidence, leave-one-dataset-out
calibration, controlled cross-backbone protocol, and computational
overhead. Where a ``better'' branch is identified below, it is
identified retrospectively and only to evaluate decision agreement.

\stitle{Fixed-gating outcomes.}
We first compare PoPr with permanently enabling or disabling the
cluster-guided loss on the same DUET backbone.
Table~\ref{tab:popr_fixed_gate} reports the probe responses, the
resulting gate decisions, and the ACC under the three strategies.

\begin{table}[t]
\centering
{\small
\setlength{\tabcolsep}{1mm}
\begin{tabular}{@{}lccccc@{}}
\toprule
Data & $\Delta Q$ & Gate & On & Off & \textbf{PoPr} \\
\midrule
Cora
& 0.1410$\pm$0.0012
& Roll. 5/5
& 72.16 & 75.97 & 75.95$\pm$0.14 \\
CiteSeer
& 0.2097$\pm$0.0014
& Keep 5/5
& 70.55 & 70.10 & 70.60$\pm$0.03 \\
ACM
& 0.2098$\pm$0.0015
& Keep 5/5
& 93.90 & 92.92 & 93.94$\pm$0.03 \\
DBLP
& 0.2344$\pm$0.0006
& Keep 5/5
& 82.21 & 80.68 & 82.23$\pm$0.03 \\
AMAP
& 0.0801$\pm$0.0028
& Roll. 5/5
& 74.04 & 80.40 & 80.44$\pm$0.05 \\
\midrule
Avg.
& -- & --
& 78.57 & 80.01 & \textbf{80.63} \\
\bottomrule
\end{tabular}
}
\caption{Fixed-gating outcomes and PoPr decisions on DUET (ACC, \%).
$\Delta Q$ and PoPr are reported as mean$\pm$std over five seeds,
whereas \textsc{Always-On} and \textsc{Always-Off} report five-seed
means. Gate reports the PoPr action
and its seed-level consistency.}
\label{tab:popr_fixed_gate}
\end{table}

As shown in Table~\ref{tab:popr_fixed_gate}, we have the following
observations. (1) The preferred gate is dataset dependent: PoPr selects
\textsc{Rollback} on Cora and AMAP and \textsc{Keep} on CiteSeer, ACM,
and DBLP. (2) PoPr closely tracks the better fixed
branch, with a mean ACC within $0.05\%$ of it on every dataset. (3)
Neither fixed strategy is safe across datasets: \textsc{Always-On} loses
up to $6.36\%$ on AMAP and \textsc{Always-Off} loses up to $1.53\%$ on
DBLP, whereas PoPr attains the best average ACC of $80.63\%$. These
results indicate that the gate decision has to be made per dataset, in
agreement with the PLP analysis in the main paper.

\stitle{Seed-level reliability.}
Across five datasets and five random seeds, all responses on Cora and
AMAP remain below the shared threshold $\epsilon=0.17$, whereas those on
CiteSeer, ACM, and DBLP remain above it. The largest rollback response
is $0.1433$, while the smallest keep response is $0.2074$, so the
reference threshold lies strictly inside the empirical gap.
Accordingly, PoPr agrees with the retrospectively better ACC gate in all
25 dataset--seed cases, so the agreement does not depend on isolated
favorable initializations.

\stitle{Cross-dataset threshold transfer.}
To assess threshold transfer without target-dataset leakage, for each
held-out dataset $D_d$, we collect the seed-level probe responses from
the remaining four datasets:
\[
\mathcal{R}_{-d}
=
\{\Delta Q_{D,s}:D\neq D_d\}.
\]
After sorting them as $r_{(1)}\leq\cdots\leq r_{(m)}$, we identify the
dominant adjacent gap by
\[
j_{-d}^{\star}
=
\arg\max_{1\leq j<m}
\bigl(r_{(j+1)}-r_{(j)}\bigr),
\;
\epsilon_{-d}
=
\tfrac{
r_{(j_{-d}^{\star})}
+
r_{(j_{-d}^{\star}+1)}
}{2}.
\]
This calibration uses neither the labels nor the probe responses of
$D_d$, and it does not require polarity labels for the remaining
datasets. Table~\ref{tab:lodo_threshold} reports the transferred
threshold and the target response interval for each held-out dataset.

\begin{table}[t]
\centering
\scriptsize
\setlength{\tabcolsep}{3.2pt}
\renewcommand{\arraystretch}{1.08}
\begin{tabular}{@{}lcccc@{}}
\toprule
Held-out & $\epsilon_{-d}$ & Target $\Delta Q$ range & Pred. & Correct \\
\midrule
AMAP     & 0.1754 & $[0.0751,0.0828]$ & \textsc{Rollback} & 5/5 \\
Cora     & 0.1451 & $[0.1400,0.1433]$ & \textsc{Rollback} & 5/5 \\
CiteSeer & 0.1754 & $[0.2086,0.2119]$ & \textsc{Keep}     & 5/5 \\
ACM      & 0.1760 & $[0.2074,0.2110]$ & \textsc{Keep}     & 5/5 \\
DBLP     & 0.1754 & $[0.2338,0.2353]$ & \textsc{Keep}     & 5/5 \\
\bottomrule
\end{tabular}
\caption{Leave-one-dataset-out dominant-gap calibration. For each
held-out dataset, $\epsilon_{-d}$ is determined exclusively from the
sorted seed-level responses of the remaining four datasets. Agreement
is evaluated against the retrospectively better fixed ACC gate.}
\label{tab:lodo_threshold}
\end{table}

All 25 target responses agree with the better fixed ACC gate under the
transferred thresholds. The reconstructed thresholds
range from $0.1451$ to $0.1760$, and all target margins remain positive,
with the smallest margin of $0.0018$ observed on Cora. Because the
threshold affects training only through the one-time binary gate, the
identical decisions under $\epsilon_{-d}$ and the shared reference
threshold imply identical post-probe training trajectories, so no
retraining is required for this comparison. The calibration thus
transfers across every dataset of the benchmark suite without access to
target-side information, which is the regime in which PoPr is applied.

\stitle{Cross-backbone applicability.}
To examine whether the PoPr decision principle is specific to DUET, we
further integrate it into CCGC and conduct a controlled experiment on
Cora. Unlike the fixed-gating comparison above, all CCGC variants branch
from the same seed-specific warm-up checkpoint within each seed. After
warm-up, \textsc{Fixed-On} activates the original high-confidence
cluster-guided contrastive objective, \textsc{Fixed-Off} continues
optimizing the warm-up objective, and PoPr probes the former branch for
30 optimizer updates before either retaining it or rolling back to the
shared checkpoint.

We note two protocol choices. First, because the magnitude of
the silhouette response can depend on the backbone, we calibrate
$\epsilon=0.03$ on a held-out development run (seed 0) and freeze it
before evaluating seeds 1--10; seed 0 is excluded from all reported
results, and the decisions on the ten evaluation seeds use no
ground-truth labels. Second, all variants are evaluated after 400
accepted optimizer updates, including the shared warm-up, and only their
final checkpoints are reported. When PoPr selects \textsc{Rollback}, the
30 discarded trial updates are counted toward runtime but not toward the
accepted-update budget, so a rollback run attempts 430 updates while the
others attempt 400. This protocol matches retained optimization progress
across the three strategies, and its absolute values are therefore
reported on their own scale rather than on the scale of the main
comparison.

\begin{table}[t]
\centering
\footnotesize
\setlength{\tabcolsep}{2pt}
\renewcommand{\arraystretch}{1.10}
\resizebox{\columnwidth}{!}{%
\begin{tabular}{@{}lcccc@{}}
\toprule
Strategy & ACC & NMI & ARI & F1 \\
\midrule
\textsc{Fixed-On}
& 64.23{\scriptsize$\pm$2.76}
& \textbf{52.60}{\scriptsize$\pm$1.96}
& 41.38{\scriptsize$\pm$3.51}
& 56.30{\scriptsize$\pm$5.51} \\
\textsc{Fixed-Off}
& 64.86{\scriptsize$\pm$3.87}
& 51.38{\scriptsize$\pm$2.48}
& \textbf{41.95}{\scriptsize$\pm$4.50}
& 58.95{\scriptsize$\pm$6.76} \\
\textbf{CCGC w/ PoPr}
& \textbf{65.34}{\scriptsize$\pm$3.53}
& 51.64{\scriptsize$\pm$2.50}
& 41.67{\scriptsize$\pm$4.32}
& \textbf{59.65}{\scriptsize$\pm$6.24} \\
\bottomrule
\end{tabular}%
}
\caption{Controlled cross-backbone decision analysis using the CCGC
backbone on Cora (mean $\pm$ standard deviation, \%) over evaluation
seeds 1--10. Seed 0 is used only for threshold calibration and is
excluded from the reported results. Within each seed, all strategies
branch from the same warm-up checkpoint and are evaluated after 400
accepted optimizer updates using their final checkpoints. The protocol
matches retained optimization progress rather than total runtime
because rolled-back trial updates are discarded.}
\label{tab:ccgc_popr}
\end{table}

As shown in Table~\ref{tab:ccgc_popr}, PoPr selects \textsc{Keep} on 2
of the 10 evaluation seeds and \textsc{Rollback} on the remaining 8, and
its decisions agree with the retrospectively better fixed branch in 7 of
10 cases under the ACC-based polarity definition. It achieves the
highest mean final ACC and F1, exceeding the corresponding better fixed
strategies by $0.48\%$ and $0.70\%$, respectively, while its NMI and ARI
lie between the two fixed strategies. The probe--then--decide principle is
therefore not specific to the DUET backbone. Under a protocol in which
every variant starts from the same checkpoint and receives the same
number of accepted updates, a threshold calibrated on one held-out run
recovers the better branch on most unseen seeds and improves the two
metrics that the gate is defined to optimize. The same calibration
procedure applies to other backbones.

\stitle{Computational overhead.}
Finally, Table~\ref{tab:overhead} reports the total training time and
the additional wall-clock cost introduced by PoPr, where the reported
PoPr cost covers the two silhouette evaluations and the parameter
checkpointing.

\begin{table}[t]
\centering
\begin{tabular}{lccc}
\toprule
Dataset & Total (s) & PoPr (s) & Overhead \\
\midrule
Cora     & 639.0  & 2.31 & 0.36\% \\
CiteSeer & 1106.7 & 2.61 & 0.24\% \\
ACM      & 508.7  & 0.98 & 0.19\% \\
DBLP     & 418.1  & 1.39 & 0.33\% \\
AMAP     & 2951.8 & 3.71 & 0.13\% \\
\bottomrule
\end{tabular}
\caption{Wall-clock cost of PoPr on a single NVIDIA RTX A4000.
``Total'' is the end-to-end training time and excludes the one-time
ARTR construction profiled in Table~\ref{tab:artr_precompute}, which is
performed once before training and is never repeated inside the
training loop. ``PoPr'' counts the two silhouette evaluations and the
parameter checkpoint; the overhead stays below $0.4\%$ on every
benchmark.}
\label{tab:overhead}
\end{table}

The measured overhead ranges from $0.13\%$ to $0.36\%$ and remains below
$0.4\%$ on all five benchmarks, indicating that the probe and rollback
operations introduce limited additional cost relative to the full
training procedure.

\subsection{Additional Hyperparameter Sensitivity}
\begin{figure*}[!htbp]
  \centering
  \includegraphics[width=\textwidth]{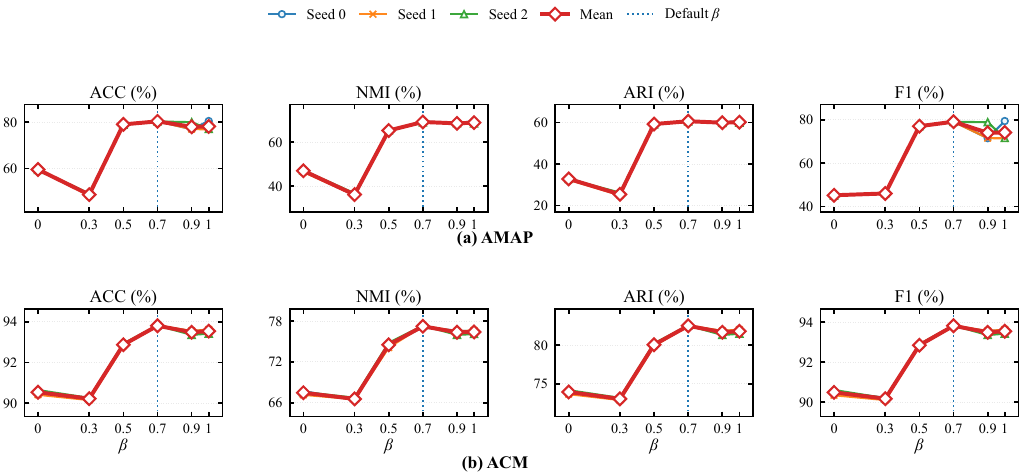}
  \caption{Sensitivity of DUET to the CBSC composition coefficient $\beta$ on AMAP and ACM. Each panel reports one clustering metric. The three thin curves denote the seed-level trajectories, the thicker curve with diamond markers denotes the mean performance, and the vertical dotted line marks the default setting $\beta=0.7$.}
  \label{fig:beta}
\end{figure*}
The coefficient $\beta$ controls the balance between the low-pass and
high-pass branches of CBSC. Figure~\ref{fig:beta} reports ACC, NMI, ARI,
and F1 under different values of $\beta$ on AMAP and ACM, averaged over
three random seeds. Although Definition~2 restricts $\beta \in (0,1)$, we additionally
plot the two endpoints as diagnostic references: $\beta = 1$
corresponds to the w/o CBSC variant of
Table~\ref{tab:ablation_full} (reported there over five seeds), whereas
$\beta = 0$ degenerates to a pure high-pass
branch with $h(0) = 0$, discarding the community-level DC component
entirely. The sharp degradation at $\beta = 0$ therefore serves as
an empirical confirmation of the DC-preservation requirement in
Lemma~1 rather than a practical configuration. All four metrics on both datasets
peak at $\beta=0.7$, confirming that combining
community-level low-frequency information with boundary-sensitive
high-frequency information is more effective than relying on either
branch alone. When the low-pass branch is heavily suppressed
($\beta\le 0.3$), ACC drops below $60\%$ on AMAP and by about $3.5$
points on ACM relative to its optimum. This behavior is consistent with the DC-normalized analysis in
Lemma~1 of the main paper: since $h(0)=\beta$, a small $\beta$ strongly
attenuates the community-level information carried by the DC response. The two datasets also exhibit different sensitivity
patterns: ACM is relatively stable around the optimum, whereas AMAP
is more sensitive, which reflects the dense and boundary-sensitive
structure of AMAP. On CiteSeer,
ACC is nearly invariant over the plotted range of $\beta$
(Figure 3 of the main paper), so its default $\beta=0.5$ lies in a
flat region and not outside the effective range.

\subsection{Visualization}
\label{sec:exp-vis}
\begin{figure*}[t]
  \centering
  \includegraphics[width=1\textwidth]{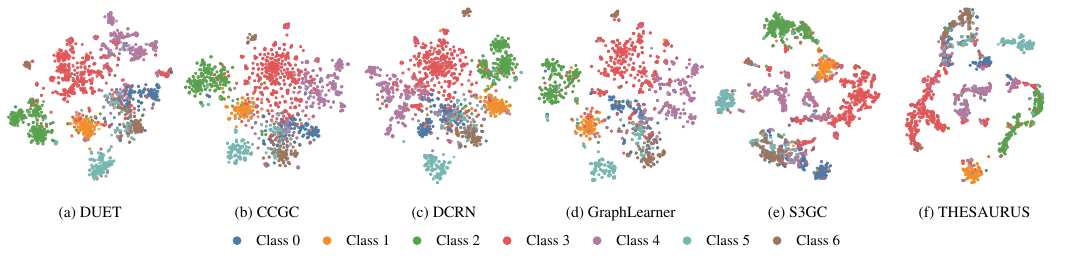}
  \caption{$t$-SNE projections of the learned node representations on
  Cora. Nodes are color-coded by their ground-truth labels. All
  embeddings are $\ell_2$-normalized before projection, and the same
  $t$-SNE configuration is used for every method.}
  \label{fig:tsne_baselines}
\end{figure*}
\stitle{Comparison with baselines.}
To intuitively compare the learned representations, we employ
$t$-SNE~\cite{vandermaaten2008tsne} to project the final node embeddings
on Cora, where nodes are color-coded by their ground-truth labels. This
visualization serves as a representative qualitative complement to the
complete quantitative comparison in the main paper. We visualize the
five baselines that are most directly related to the representation and
view-design problems studied by DUET, namely the contrastive methods
DCRN and CCGC, which represent the paradigm targeted by our View
Homogenization analysis, together with the recent strong baselines
S$^3$GC, GraphLearner, and THESAURUS.
The omitted methods, namely DAEGC, SDCN, and DFCN, primarily follow
reconstruction-based generative paradigms, and none of them attains a
best or second-best result on any Cora metric in the main comparison
table, so the qualitative comparison against the leading competitors is
preserved. Their complete quantitative results remain reported in that
table, and the current layout also keeps the visibility of local cluster
overlap that a nine-panel figure would reduce. As shown in
Figure~\ref{fig:tsne_baselines}, we have the following observations.

(1) \ourmodel\ produces compact and clearly separated clusters. Classes
1, 2, and 5 form tight regions that are well isolated from the rest of
the projection, and class 3 occupies a single coherent area instead of
being dispersed across the embedding space.

(2) CCGC and GraphLearner exhibit more mixed embedding distributions,
in which the nodes of class 3 are scattered over a wide area and
intermixed with class 4. This is consistent with our analysis of View
Homogenization: when the two views are differentiated along a single
axis, both remain dominated by similar low-pass responses, so nodes near
the boundary of these two classes receive a weak discriminative signal.
By composing a boundary-sensitive spectral response with an
attribute-routed topological view, \ourmodel\ preserves the separation
of these classes.

(3) S$^3$GC and THESAURUS instead yield elongated filamentary
structures, along which several classes remain intertwined, although
THESAURUS attains the strongest baseline accuracy on Cora. Such
projections complement the quantitative comparison.

\begin{figure}[!htbp]
  \centering
  \includegraphics[width=\columnwidth]{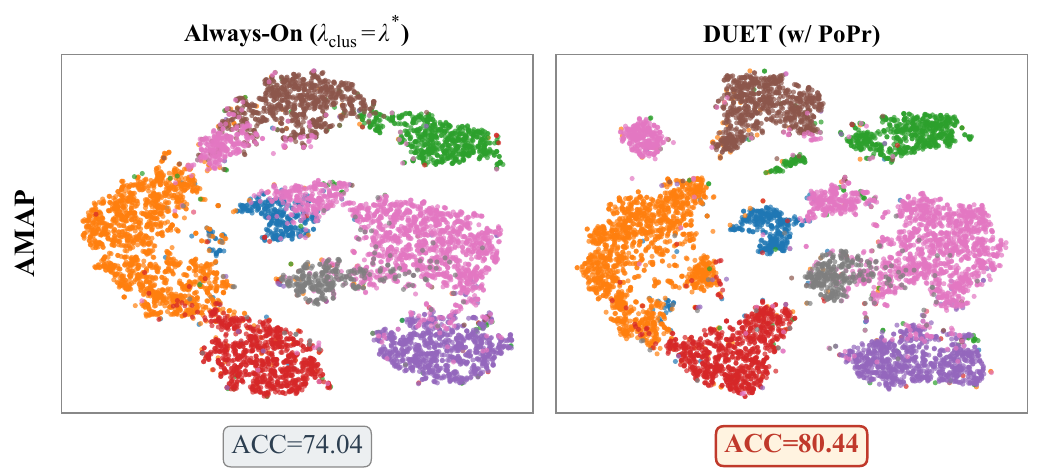}
  \caption{$t$-SNE on AMAP: \textsc{Always-On} versus PoPr rollback.
  Colors show ground-truth classes; boxes report ACC.}
  \label{fig:tsne}
\end{figure}

\stitle{Effect of the PoPr rollback.}
We further visualize the effect of the gate decision itself.
Figure~\ref{fig:tsne} contrasts the embeddings obtained under
\textsc{Always-On} and under \ourmodel\ with PoPr on AMAP, the dataset
with the strongest negative polarity. Under \textsc{Always-On}, the
cluster-guided loss consolidates early pseudo-label noise, which
matches the $6.36\%$ ACC degradation reported in
Table~\ref{tab:popr_fixed_gate}. After PoPr rolls the loss back, the
same backbone produces visibly more compact and better separated
clusters. This contrast indicates that the benefit of PoPr on
negative-polarity datasets comes from preventing a harmful training
signal, not from an additional representation-learning component.

\section*{Acknowledgments}
  The work is supported in part by the  National Natural Science Foundation of China under Grant 62402399. The experiments are supported by the High Performance Computing clusters  and the  Large-Scale Instrument Sharing Platform (H20 GPU Server) at Southwest University. Longlong Lin is the corresponding author.
\bibliography{aaai2027}

@inproceedings{wang2019daegc,
  title     = {Attributed Graph Clustering: A Deep Attentional Embedding Approach},
  author    = {Wang, Chun and Pan, Shirui and Hu, Ruiqi and Long, Guodong and Jiang, Jing and Zhang, Chengqi},
  booktitle = {Proceedings of the Twenty-Eighth International Joint Conference on Artificial Intelligence (IJCAI)},
  pages     = {3670--3676},
  year      = {2019}
}

@inproceedings{bo2020sdcn,
  title     = {Structural Deep Clustering Network},
  author    = {Bo, Deyu and Wang, Xiao and Shi, Chuan and Zhu, Meiqi and Lu, Wenhao and Cui, Peng},
  booktitle = {Proceedings of the Web Conference (WWW)},
  pages     = {1400--1410},
  year      = {2020}
}

@inproceedings{tu2021dfcn,
  title     = {Deep Fusion Clustering Network},
  author    = {Tu, Wenxuan and Zhou, Sihang and Liu, Xinwang and Guo, Xifeng and Cai, Zhiping and Zhu, En and Cheng, Jieren},
  booktitle = {Proceedings of the AAAI Conference on Artificial Intelligence},
  volume    = {35},
  number    = {11},
  pages     = {9978--9987},
  year      = {2021}
}

@inproceedings{liu2022dcrn,
  title     = {Deep Graph Clustering via Dual Correlation Reduction},
  author    = {Liu, Yue and Tu, Wenxuan and Zhou, Sihang and Liu, Xinwang and Song, Linxuan and Yang, Xihong and Zhu, En},
  booktitle = {Proceedings of the AAAI Conference on Artificial Intelligence},
  volume    = {36},
  number    = {7},
  pages     = {7603--7611},
  year      = {2022}
}

@inproceedings{zhao2021gdcl,
  title     = {Graph Debiased Contrastive Learning with Joint Representation Clustering},
  author    = {Zhao, Han and Yang, Xu and Wang, Zhao and Yang, Erkun and Deng, Cheng},
  booktitle = {Proceedings of the Thirtieth International Joint Conference on Artificial Intelligence (IJCAI)},
  pages     = {3434--3440},
  year      = {2021}
}

@article{liu2023scgc,
  title   = {Simple Contrastive Graph Clustering},
  author  = {Liu, Yue and Yang, Xihong and Zhou, Sihang and Liu, Xinwang and Wang, Siwei and Liang, Ke and Tu, Wenxuan and Li, Liang},
  journal = {IEEE Transactions on Neural Networks and Learning Systems},
  volume  = {35},
  number  = {10},
  pages   = {13789--13800},
  year    = {2024},
  doi     = {10.1109/TNNLS.2023.3271871}
}

@inproceedings{liu2023hsan,
  title     = {Hard Sample Aware Network for Contrastive Deep Graph Clustering},
  author    = {Liu, Yue and Yang, Xihong and Zhou, Sihang and Liu, Xinwang and Wang, Zhen and Liang, Ke and Tu, Wenxuan and Li, Liang and Duan, Jingcan and Chen, Cancan},
  booktitle = {Proceedings of the AAAI Conference on Artificial Intelligence},
  volume    = {37},
  number    = {7},
  pages     = {8914--8922},
  year      = {2023}
}

@inproceedings{yang2023ccgc,
  title     = {Cluster-Guided Contrastive Graph Clustering Network},
  author    = {Yang, Xihong and Liu, Yue and Zhou, Sihang and Wang, Siwei and Tu, Wenxuan and Zheng, Qun and Liu, Xinwang and Fang, Liming and Zhu, En},
  booktitle = {Proceedings of the AAAI Conference on Artificial Intelligence},
  volume    = {37},
  number    = {9},
  pages     = {10834--10842},
  year      = {2023}
}

@inproceedings{liu2025coata,
  title     = {{CoATA}: Effective Co-Augmentation of Topology and Attribute for Graph Neural Networks},
  author    = {Liu, Tao and Lin, Longlong and Yu, Yunfeng and Ou, Xi and Zhang, Youan and Ye, Zhiqiu and Jia, Tao},
  booktitle = {Proceedings of the 2025 International Conference on Multimedia Retrieval (ICMR)},
  pages     = {851--860},
  year      = {2025},
  doi       = {10.1145/3731715.3733291}
}

@inproceedings{yang2024graphlearner,
  title     = {{GraphLearner}: Graph Node Clustering with Fully Learnable Augmentation},
  author    = {Yang, Xihong and Min, Erxue and Liang, Ke and Liu, Yue and Wang, Siwei and Zhou, Sihang and Wu, Huijun and Liu, Xinwang and Zhu, En},
  booktitle = {Proceedings of the 32nd ACM International Conference on Multimedia (MM)},
  pages     = {5517--5526},
  year      = {2024},
  doi       = {10.1145/3664647.3680602}
}

@inproceedings{deng2025thesaurus,
  title     = {{THESAURUS}: Contrastive Graph Clustering by Swapping Fused {Gromov-Wasserstein} Couplings},
  author    = {Deng, Bowen and Wang, Tong and Fu, Lele and Huang, Sheng and Chen, Chuan and Zhang, Tao},
  booktitle = {Proceedings of the AAAI Conference on Artificial Intelligence},
  volume    = {39},
  number    = {15},
  pages     = {16199--16207},
  year      = {2025},
  doi       = {10.1609/aaai.v39i15.33779}
}

@inproceedings{locatello2019challenging,
  title     = {Challenging Common Assumptions in the Unsupervised
               Learning of Disentangled Representations},
  author    = {Locatello, Francesco and Bauer, Stefan and Lucic, Mario
               and R{\"a}tsch, Gunnar and Gelly, Sylvain and
               Sch{\"o}lkopf, Bernhard and Bachem, Olivier},
  booktitle = {Proceedings of the 36th International Conference on
               Machine Learning (ICML)},
  pages     = {4114--4124},
  year      = {2019}
}

@inproceedings{hassani2020mvgrl,
  title     = {Contrastive Multi-View Representation Learning on Graphs},
  author    = {Hassani, Kaveh and Khasahmadi, Amir Hosein},
  booktitle = {Proceedings of the 37th International Conference on Machine Learning (ICML)},
  pages     = {4116--4126},
  year      = {2020}
}

@inproceedings{yang2023convert,
  title     = {{CONVERT}: Contrastive Graph Clustering with Reliable Augmentation},
  author    = {Yang, Xihong and Tan, Cheng and Liu, Yue and Liang, Ke and Wang, Siwei and Zhou, Sihang and Xia, Jun and Li, Stan Z. and Liu, Xinwang and Zhu, En},
  booktitle = {ACM MM},
  pages     = {319--327},
  year      = {2023}
}

@inproceedings{xia2022progcl,
  title     = {{ProGCL}: Rethinking Hard Negative Mining in Graph Contrastive Learning},
  author    = {Xia, Jun and Wu, Lirong and Wang, Ge and Chen, Jintao and Li, Stan Z.},
  booktitle = {Proceedings of the 39th International Conference on Machine Learning (ICML)},
  pages     = {24332--24346},
  year      = {2022}
}

@article{shaheen2025rdc,
  title   = {Rethinking Deep Clustering Paradigms: Self-Supervision Is All You Need},
  author  = {Shaheen, Amal and Mrabah, Nairouz and Ksantini, Riadh and Alqaddoumi, Abdulla},
  journal = {Neural Networks},
  volume  = {181},
  pages   = {106773},
  year    = {2025},
  doi     = {10.1016/j.neunet.2024.106773}
}

@article{liu2022survey,
  title   = {A Survey of Deep Graph Clustering: Taxonomy, Challenge, Application, and Open Resource},
  author  = {Liu, Yue and Xia, Jun and Wu, Benyu and Zhou, Sihang and Yang, Xihong and Liang, Ke and Fan, Chenchen and Zhuang, Yan and Yu, Guoxian and Li, Stan Z. and Liu, Xinwang and He, Kunlun},
  journal = {IEEE Transactions on Knowledge and Data Engineering},
  volume  = {38},
  number  = {6},
  pages   = {3365--3384},
  year    = {2026},
  doi     = {10.1109/TKDE.2026.3669747}
}

@inproceedings{kipf2017gcn,
  title     = {Semi-Supervised Classification with Graph Convolutional Networks},
  author    = {Kipf, Thomas N. and Welling, Max},
  booktitle = {International Conference on Learning Representations (ICLR)},
  year      = {2017}
}

@inproceedings{velickovic2019dgi,
  title     = {Deep Graph Infomax},
  author    = {Veli{\v{c}}kovi{\'c}, Petar and Fedus, William and Hamilton, William L. and Li{\`o}, Pietro and Bengio, Yoshua and Hjelm, R. Devon},
  booktitle = {International Conference on Learning Representations (ICLR)},
  year      = {2019}
}

@inproceedings{kipf2016vgae,
  title     = {Variational Graph Auto-Encoders},
  author    = {Kipf, Thomas N. and Welling, Max},
  booktitle = {NeurIPS Workshop on Bayesian Deep Learning},
  year      = {2016}
}

@inproceedings{velickovic2018gat,
  title     = {Graph Attention Networks},
  author    = {Veli{\v{c}}kovi{\'c}, Petar and Cucurull, Guillem and Casanova, Arantxa and Romero, Adriana and Li{\`o}, Pietro and Bengio, Yoshua},
  booktitle = {International Conference on Learning Representations (ICLR)},
  year      = {2018}
}

@inproceedings{chen2020simclr,
  title     = {A Simple Framework for Contrastive Learning of Visual Representations},
  author    = {Chen, Ting and Kornblith, Simon and Norouzi, Mohammad and Hinton, Geoffrey},
  booktitle = {Proceedings of the 37th International Conference on Machine Learning (ICML)},
  pages     = {1597--1607},
  year      = {2020}
}

@inproceedings{zhu2020grace,
  title     = {Deep Graph Contrastive Representation Learning},
  author    = {Zhu, Yanqiao and Xu, Yichen and Yu, Feng and Liu, Qiang and Wu, Shu and Wang, Liang},
  booktitle = {ICML Workshop on Graph Representation Learning and Beyond},
  year      = {2020}
}

@inproceedings{zhu2021gca,
  title     = {Graph Contrastive Learning with Adaptive Augmentation},
  author    = {Zhu, Yanqiao and Xu, Yichen and Yu, Feng and Liu, Qiang and Wu, Shu and Wang, Liang},
  booktitle = {Proceedings of the Web Conference (WWW)},
  pages     = {2069--2080},
  year      = {2021}
}

@inproceedings{you2020graphcl,
  title     = {Graph Contrastive Learning with Augmentations},
  author    = {You, Yuning and Chen, Tianlong and Sui, Yongduo and Chen, Ting and Wang, Zhangyang and Shen, Yang},
  booktitle = {Advances in Neural Information Processing Systems (NeurIPS)},
  volume    = {33},
  pages     = {5812--5823},
  year      = {2020}
}

@inproceedings{macqueen1967kmeans,
  title     = {Some Methods for Classification and Analysis of Multivariate Observations},
  author    = {MacQueen, James},
  booktitle = {Proceedings of the 5th Berkeley Symposium on Mathematical Statistics and Probability},
  volume    = {1},
  pages     = {281--297},
  year      = {1967}
}

@article{rousseeuw1987silhouette,
  title   = {Silhouettes: A Graphical Aid to the Interpretation and Validation of Cluster Analysis},
  author  = {Rousseeuw, Peter J.},
  journal = {Journal of Computational and Applied Mathematics},
  volume  = {20},
  pages   = {53--65},
  year    = {1987}
}

@inproceedings{cao2020s3vdc,
  title     = {Simple, Scalable, and Stable Variational Deep Clustering},
  author    = {Cao, Lele and Asadi, Sahar and Zhu, Wenfei and Schmidli, Christian and Sj{\"o}berg, Michael},
  booktitle = {Proceedings of the European Conference on Machine Learning and Principles and Practice of Knowledge Discovery in Databases (ECML PKDD)},
  pages     = {108--124},
  year      = {2020}
}

@inproceedings{kumar2010selfpaced,
  title     = {Self-Paced Learning for Latent Variable Models},
  author    = {Kumar, M. Pawan and Packer, Benjamin and Koller, Daphne},
  booktitle = {Advances in Neural Information Processing Systems (NIPS)},
  pages     = {1189--1197},
  year      = {2010}
}

@inproceedings{bengio2009curriculum,
  title     = {Curriculum Learning},
  author    = {Bengio, Yoshua and Louradour, J{\'e}r{\^o}me and Collobert, Ronan and Weston, Jason},
  booktitle = {Proceedings of the 26th International Conference on Machine Learning (ICML)},
  pages     = {41--48},
  year      = {2009}
}

@inproceedings{chen2018gradnorm,
  title     = {{GradNorm}: Gradient Normalization for Adaptive Loss Balancing in Deep Multitask Networks},
  author    = {Chen, Zhao and Badrinarayanan, Vijay and Lee, Chen-Yu and Rabinovich, Andrew},
  booktitle = {Proceedings of the 35th International Conference on Machine Learning (ICML)},
  pages     = {794--803},
  year      = {2018}
}

@inproceedings{liu2019dwa,
  title     = {End-to-End Multi-Task Learning with Attention},
  author    = {Liu, Shikun and Johns, Edward and Davison, Andrew J.},
  booktitle = {Proceedings of the IEEE Conference on Computer Vision and Pattern Recognition (CVPR)},
  pages     = {1871--1880},
  year      = {2019}
}

@inproceedings{kendall2018uncertainty,
  title     = {Multi-Task Learning Using Uncertainty to Weigh Losses for Scene Geometry and Semantics},
  author    = {Kendall, Alex and Gal, Yarin and Cipolla, Roberto},
  booktitle = {Proceedings of the IEEE Conference on Computer Vision and Pattern Recognition (CVPR)},
  pages     = {7482--7491},
  year      = {2018}
}

@inproceedings{chen2024polygcl,
  title     = {{PolyGCL}: Graph Contrastive Learning via Learnable Spectral Polynomial Filters},
  author    = {Chen, Jingyu and Lei, Runlin and Wei, Zhewei},
  booktitle = {The Twelfth International Conference on Learning Representations (ICLR)},
  year      = {2024}
}

@inproceedings{bo2021fagcn,
  title     = {Beyond Low-frequency Information in Graph Convolutional Networks},
  author    = {Bo, Deyu and Wang, Xiao and Shi, Chuan and Shen, Huawei},
  booktitle = {Proceedings of the AAAI Conference on Artificial Intelligence},
  volume    = {35},
  number    = {5},
  pages     = {3950--3957},
  year      = {2021}
}

@inproceedings{devvrit2022s3gc,
  title     = {{S3GC}: Scalable Self-Supervised Graph Clustering},
  author    = {Devvrit, Fnu and Sinha, Aditya and Dhillon, Inderjit S. and Jain, Prateek},
  booktitle = {Advances in Neural Information Processing Systems (NeurIPS)},
  year      = {2022}
}

@article{vandermaaten2008tsne,
  author  = {Laurens van der Maaten and Geoffrey Hinton},
  title   = {Visualizing Data using t-SNE},
  journal = {Journal of Machine Learning Research},
  volume  = {9},
  pages   = {2579--2605},
  year    = {2008}
}

@inproceedings{lin2024psmc,
  title     = {{PSMC}: Provable and Scalable Algorithms for Motif Conductance Based Graph Clustering},
  author    = {Lin, Longlong and Jia, Tao and Wang, Zeli and Zhao, Jin and Li, Rong-Hua},
  booktitle = {Proceedings of the 30th ACM SIGKDD Conference on Knowledge Discovery and Data Mining (KDD)},
  pages     = {1793--1803},
  year      = {2024},
  doi       = {10.1145/3637528.3671666}
}

@inproceedings{lin2026biclique,
  title     = {Scalable and Provable Biclique-Preserving Clustering: The Power of Counting-based Approaches},
  author    = {Lin, Longlong and Wang, Zeli and Li, Rong-Hua and Dai, Xiaohai and Ni, Li and Zhao, Jin},
  booktitle = {Proceedings of the ACM Web Conference (WWW)},
  pages     = {559--570},
  year      = {2026},
  doi       = {10.1145/3774904.3792116}
}

@inproceedings{ni2026ahc,
  title     = {From Representation to Clusters: A Contrastive Learning Approach for Attributed Hypergraph Clustering},
  author    = {Ni, Li and Zeng, Shuaikang and Mu, Lin and Lin, Longlong},
  booktitle = {Proceedings of the ACM Web Conference (WWW)},
  pages     = {1080--1091},
  year      = {2026},
  doi       = {10.1145/3774904.3792432}
}

@inproceedings{yu2024gsdgnn,
  title     = {{GSD-GNN}: Generalizable and Scalable Algorithms for Decoupled Graph Neural Networks},
  author    = {Yu, Yunfeng and Lin, Longlong and Liu, Qiyu and Wang, Zeli and Ou, Xi and Jia, Tao},
  booktitle = {Proceedings of the 2024 International Conference on Multimedia Retrieval (ICMR)},
  pages     = {64--72},
  year      = {2024},
  doi       = {10.1145/3652583.3658051}
}

@inproceedings{wang2026lnahc,
  title     = {{LNAHC}: Lightweight Neural Attributed Hypergraph Clustering via Multi-Hop Attributed {HNCut}},
  author    = {Wang, Yihan and Lin, Longlong and Zhao, Jin and Wang, Zeli},
  booktitle = {Proceedings of the 34th ACM International Conference on Multimedia (MM)},
  year      = {2026},
  doi       = {10.1145/3767308.3835661}
}

@article{lin2026ncsac,
  title   = {{NCSAC}: Effective Neural Community Search via Attribute-Augmented Conductance},
  author  = {Lin, Longlong and Li, Quanao and Qiao, Miao and Wang, Zeli and Zhao, Jin and Li, Rong-Hua and Luo, Xin and Jia, Tao},
  journal = {IEEE Transactions on Knowledge and Data Engineering},
  volume  = {38},
  number  = {2},
  pages   = {1221--1235},
  year    = {2026},
  doi     = {10.1109/TKDE.2025.3630626}
}

@article{lin2025provable,
  title   = {Provable Higher-Order Graph Clustering: The Power of Peeling-Based Approaches},
  author  = {Lin, Longlong and Wang, Zeli and Li, Rong-Hua and Liu, Qiyu and Qin, Hongchao and Zhao, Jin},
  journal = {IEEE Transactions on Knowledge and Data Engineering},
  volume  = {37},
  number  = {9},
  pages   = {5568--5583},
  year    = {2025},
  doi     = {10.1109/TKDE.2025.3579811}
}

@article{lin2026dualgcn,
  title   = {Dual Channel Graph Convolutional Networks via Personalized {PageRank}},
  author  = {Lin, Longlong and Luo, Xin},
  journal = {IEEE/CAA Journal of Automatica Sinica},
  volume  = {13},
  number  = {1},
  pages   = {221--223},
  year    = {2026},
  doi     = {10.1109/JAS.2025.125492}
}

@article{lin2025conductance,
  title   = {Effective and Efficient Conductance-Based Community Search at Billion Scale},
  author  = {Lin, Longlong and He, Yue and Chen, Wei and Yuan, Pingpeng and Li, Rong-Hua and Jia, Tao},
  journal = {IEEE Transactions on Big Data},
  volume  = {11},
  number  = {6},
  pages   = {3170--3184},
  year    = {2025},
  doi     = {10.1109/TBDATA.2025.3588028}
}

\end{document}